\documentclass[10pt,letterpaper]{article}

\newcommand{\AffMark}[1]{\texorpdfstring{\textsuperscript{#1}}{}}
\newcommand{\AuthorNames}{%
  Yizhong Zhang\AffMark{1}, Haotian Zhang\AffMark{1}, Ao Yu\AffMark{1},
  Zhenya Huang\AffMark{1}, Qi Liu\AffMark{1}, Shijin Wang\AffMark{2}}
\newcommand{\Affiliations}{%
  \AffMark{1}University of Science and Technology of China, China\\
  \AffMark{2}iFLYTEK Co., Ltd., China}
\newcommand{\CodeURL}{https://anonymous.4open.science/r/Skill-CoE-2737}

\usepackage[margin=1in]{geometry}
\usepackage[T1]{fontenc}
\usepackage{times}
\usepackage{amsmath,amssymb}
\usepackage{graphicx}
\usepackage{wrapfig}
\usepackage[table]{xcolor}
\usepackage{booktabs,tabularx}
\usepackage{enumitem}
\usepackage{float,algorithm,algpseudocode}
\usepackage[font=small,labelfont=bf,skip=5pt]{caption}
\usepackage{tcolorbox}
\tcbuselibrary{skins,breakable}
\usepackage[authoryear,round]{natbib}
\usepackage{xurl}
\usepackage[hypertexnames=false]{hyperref}
\definecolor{linkblue}{HTML}{174D78}
\hypersetup{colorlinks=true,linkcolor=linkblue,citecolor=linkblue,urlcolor=linkblue,
  pdftitle={Beyond Initial Skills: Contrast-Guided Skill Evolution for Robust Learning in LLM Agents},
  pdfauthor={\AuthorNames}}
\newcommand{\CodeLink}{\expandafter\url\expandafter{\CodeURL}}

\definecolor{promptframe}{HTML}{41464D}
\definecolor{promptbody}{HTML}{F4F5F6}
\newtcolorbox{skillprompt}[1]{
  enhanced,breakable,colback=promptbody,colframe=promptframe,
  colbacktitle=promptframe,coltitle=white,fonttitle=\bfseries,
  title={#1},boxrule=0.7pt,arc=2mm,
  left=3mm,right=3mm,top=2.5mm,bottom=2.5mm,
  before skip=8pt,after skip=8pt,fontupper=\small,
  before upper={\raggedright\setlength{\parindent}{0pt}\setlength{\parskip}{5pt}},
  title after break={#1\ (continued)}}
\newcommand{\promptfield}[1]{\texttt{\{\detokenize{#1}\}}}

\title{Beyond Initial Skills: Contrast-Guided Skill Evolution\\
  for Robust Learning in LLM Agents}
\author{\AuthorNames}
\date{}

\makeatletter
\renewcommand{\@maketitle}{%
  \begin{center}
    {\LARGE\bfseries \@title\par}
    \vspace{1em}
    {\large \@author\par}
    \vspace{0.3em}
    {\normalsize \Affiliations\par}
  \end{center}
}
\makeatother

\begin{document}
\maketitle

\begin{abstract}
Large language model (LLM) agents can learn continually by accumulating and updating external procedural skills while keeping their model parameters frozen. Existing approaches typically evolve these skills by revising prior skills based on interaction experiences collected from new tasks.
However, we find that their learning gains vary substantially with initial skills, even under the same sequence of subsequent training tasks, resulting in unstable or even negative skill evolution.
Further analysis shows that initial skills influence both the experiences collected through agent interactions and the subsequent skill updates, causing their effects to persist throughout the evolution process.
To enable robust skill evolution beyond initial skills, we propose \textbf{Skill-CoE}, a \textbf{Co}ntrast-guided skill \textbf{E}volution framework that explores alternative skill update directions and leverages their complementary strengths for effective updates.
Specifically, given the same interaction experience, Skill-CoE constructs two evolution candidates by revising the current skill and reconstructing a new skill, respectively. It then compares their executions on the same tasks using a pairwise preference objective, with the current skill serving as a fixed reference to identify complementary strengths. Guided by these comparisons, Skill-CoE recombines the candidates to incorporate useful new procedures while preserving effective existing experience. Experiments on ALFWorld, AppWorld, ScienceWorld, and SpreadsheetBench show that Skill-CoE consistently achieves stable learning gains across all evaluated initial skills and outperforms existing methods in final test performance.
Code is available at \CodeLink.
\end{abstract}

\section{Introduction}
\label{sec:introduction}

Large language model (LLM) agents can solve complex tasks through planning, tool use, and environmental interaction~\citep{yao2023react,schick2023toolformer,ichter2023saycan}, while sustained operation further requires learning from past successes and failures to improve future decisions \citep{yao2023react,zheng2025lifelong}. A promising approach to continual agent learning is to accumulate and update external knowledge from interaction experience while keeping model parameters frozen \citep{park2023generative,shinn2023reflexion,yuksekgonul2025textgrad,xu2025amem,ouyang2026reasoningbank}. Among different forms of external knowledge, skills encode reusable procedural knowledge through applicability conditions, action steps, and execution constraints, allowing agents to retrieve and apply them across tasks \citep{ding2026agentskill}. Early studies focused on accumulating and composing executable skill programs \citep{wang2023voyager}, while subsequent work explored more abstract and hierarchical skill representations and extracted reusable skills from execution trajectories \citep{yu2026polyskill,wang2026skillx,ni2026trace2skill}. More recently, skills themselves have been treated as optimization targets, with execution feedback used to iteratively refine their content and improve subsequent task execution \citep{ma2026skillgen,liu2026skillrevise,mi2026skillpro,yang2026skillopt}.

Despite this progress, repeatedly evolving skills from their current state raises the question of whether subsequent learning depends on where the evolution starts. A related phenomenon has been observed in deep reinforcement learning, where biases induced by early experience can prevent models from effectively incorporating useful evidence encountered later \citep{nikishin2022primacy}. We therefore ask whether continual learning through external skills is similarly sensitive to skill initialization. To investigate this, we construct distinct initial skills from training tasks of varying difficulty using a standardized interaction and skill-distillation procedure, and then expose agents initialized with these skills to the same sequence of subsequent training tasks (Section~\ref{sec:initialization-sensitivity}; protocol in Appendix~\ref{app:task-splits}). Figure~\ref{fig:initialization-motivation} illustrates the results on the ALFWorld benchmark~\citep{shridhar2021alfworld} for three recent representative methods, SkillOpt~\citep{yang2026skillopt}, Skill-Pro~\citep{mi2026skillpro}, and ACE~\citep{zhang2026ace}.
As shown in Figure~\ref{fig:initialization-motivation}(a), existing methods exhibit substantially different test-set learning gains across initial skills, with some yielding negative gains. Figure~\ref{fig:initialization-motivation}(b) further shows that their validation performance may plateau or fluctuate during learning. These results reveal a clear sensitivity to skill initialization and motivate us to develop a more robust skill evolution approach that can consistently benefit from new experience across different initial skills.

\begin{figure}[tbp]
    \centering
    \includegraphics[width=\linewidth]{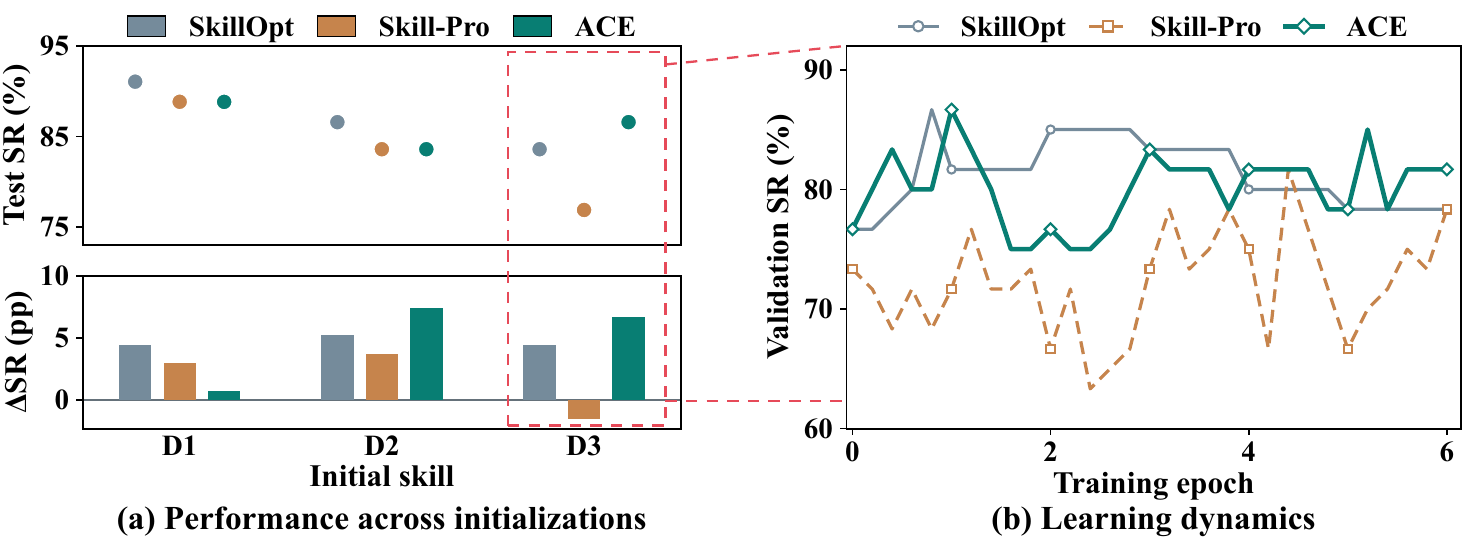}
    \caption{Learning from different initial skills on ALFWorld. \textbf{(a)} Final test SR (top) and gains over each method's initial performance (bottom, percentage points). D1--D3 correspond to Easy, Medium, and Hard source tasks (Section~\ref{sec:experimental-setup}). \textbf{(b)} Validation SR during learning from D3.}
    \label{fig:initialization-motivation}
\end{figure}

Building on these observations, we further investigate why the influence of initial skills persists throughout subsequent learning. Existing methods typically evolve skills by repeatedly revising the current skill based on newly collected interaction experience. Each revised skill then guides subsequent interactions and serves as the basis for the next update, allowing the influence of initial skills to propagate through successive interaction and update cycles~\citep{ding2026agentskill}. Achieving robust skill evolution across different initial skills therefore presents two key challenges. \textbf{C1:} How can we explore effective update directions beyond the structure imposed by the current skill? \textbf{C2:} As different update directions may improve some behaviors while degrading others, how can we identify their complementary strengths and leverage them for more effective skill updates?

To address these challenges, we propose \textbf{Skill-CoE}, a \textbf{Co}ntrast-guided skill \textbf{E}volution framework for robust skill evolution in LLM agents. To be specific, given the same interaction experience, Skill-CoE first explores two alternative update directions by revising the current skill and reconstructing a new skill directly from experience \textbf{(C1)}. It then contrasts their executions on the same tasks to identify complementary behavioral strengths \textbf{(C2)}. We adapt a pairwise preference objective from DPO \citep{rafailov2023dpo}, using the current skill as a fixed reference to quantify the behavioral changes induced by each update direction. The resulting contrasts guide skill recombination to incorporate useful procedures while preserving effective existing behaviors.
Finally, extensive experiments on ALFWorld~\citep{shridhar2021alfworld}, AppWorld~\citep{trivedi2024appworld}, ScienceWorld~\citep{wang2022scienceworld}, and SpreadsheetBench~\citep{ma2024spreadsheetbench} demonstrate that Skill-CoE enables robust skill evolution across different initial skills and consistently improves final task performance.
Our contributions are summarized as follows:

\begin{itemize}[leftmargin=*, itemsep=0.8pt]
\item We systematically investigate the sensitivity of skill evolution to initial skills, showing that existing methods can yield substantially different, and even negative, learning gains across initial skills despite following the same sequence of subsequent training tasks.

\item We propose Skill-CoE, a contrast-guided skill evolution framework that explores alternative update directions beyond the structure of the current skill and contrasts their behavioral changes to identify complementary strengths for effective skill recombination.

\item We demonstrate that Skill-CoE outperforms baselines across four benchmarks and achieves positive learning gains across initial skills on ALFWorld and AppWorld. Ablations and process analyses further establish the effectiveness of its key components.

\end{itemize}

\section{Preliminaries}
\label{sec:3}

\subsection{Agent Interaction and Skill Updates}
\label{sec:3.1}

With LLM parameters $\theta$ frozen, an agent uses the current skill $\omega_k$ to execute a task batch $\mathcal T_k$ and updates the skill based on the resulting interaction experience. Each skill encodes procedural knowledge in terms of applicability conditions, action steps, and execution constraints. For each task $x\in\mathcal T_k$, the interaction trajectory and the resulting batch experience are defined as:
\begin{equation}
\tau_{k,x}\sim\pi_\theta(\cdot\mid x,\omega_k),
\qquad
\mathcal D_k=\{(x,\tau_{k,x},R(\tau_{k,x})) : x\in\mathcal T_k\},
\tag{1}\label{eq:1}
\end{equation}
where $\pi_\theta$ denotes the trajectory distribution conditioned on task $x$ and skill $\omega_k$. Each trajectory $\tau_{k,x}$ consists of agent outputs, actions, and environment observations, and $R(\tau_{k,x})\in\mathbb R$ denotes its environment return. The agent then updates the skill as $\omega_{k+1}=\mathcal U(\omega_k,\mathcal D_k)$, which is used to execute the next task batch.
The update operator $\mathcal U$ generates, evaluates, and selects candidate skills using the collected experience. Section~\ref{sec:4} presents our instantiation of $\mathcal U$, while Appendix~\ref{app:A} provides the complete algorithm and implementation details.

\subsection{Direct Preference Optimization}
\label{sec:3.2}

Direct Preference Optimization (DPO) \citep{rafailov2023dpo} learns a policy from a preference dataset $\mathcal P$, where each tuple $(x,y^+,y^-)$ indicates that response $y^+$ is preferred to $y^-$ for the same input $x$. Given a trainable policy $\pi_\varphi$ and a fixed reference policy $\pi_{\mathrm{ref}}$, DPO minimizes:
\begin{equation}
\mathcal L_{\mathrm{DPO}}(\varphi)
=-\mathbb E_{(x,y^+,y^-)\sim\mathcal P}
\left[
\log\sigma\left(
\beta\log\frac{\pi_\varphi(y^+\mid x)}{\pi_{\mathrm{ref}}(y^+\mid x)}
-\beta\log\frac{\pi_\varphi(y^-\mid x)}{\pi_{\mathrm{ref}}(y^-\mid x)}
\right)
\right],
\tag{2}\label{eq:2}
\end{equation}
where $\sigma(t)=(1+\exp(-t))^{-1}$ is the logistic sigmoid and $\beta>0$ scales the relative log-probability difference. The objective updates $\varphi$ to increase the log-probability gap between preferred and dispreferred responses relative to the reference policy. We borrow this objective's pairwise, fixed-reference form to optimize skill text rather than model parameters (Section~\ref{sec:4.3.1}).

\section{Method}
\label{sec:4}

\begin{figure}[tbp]
    \centering
    \includegraphics[width=\linewidth]{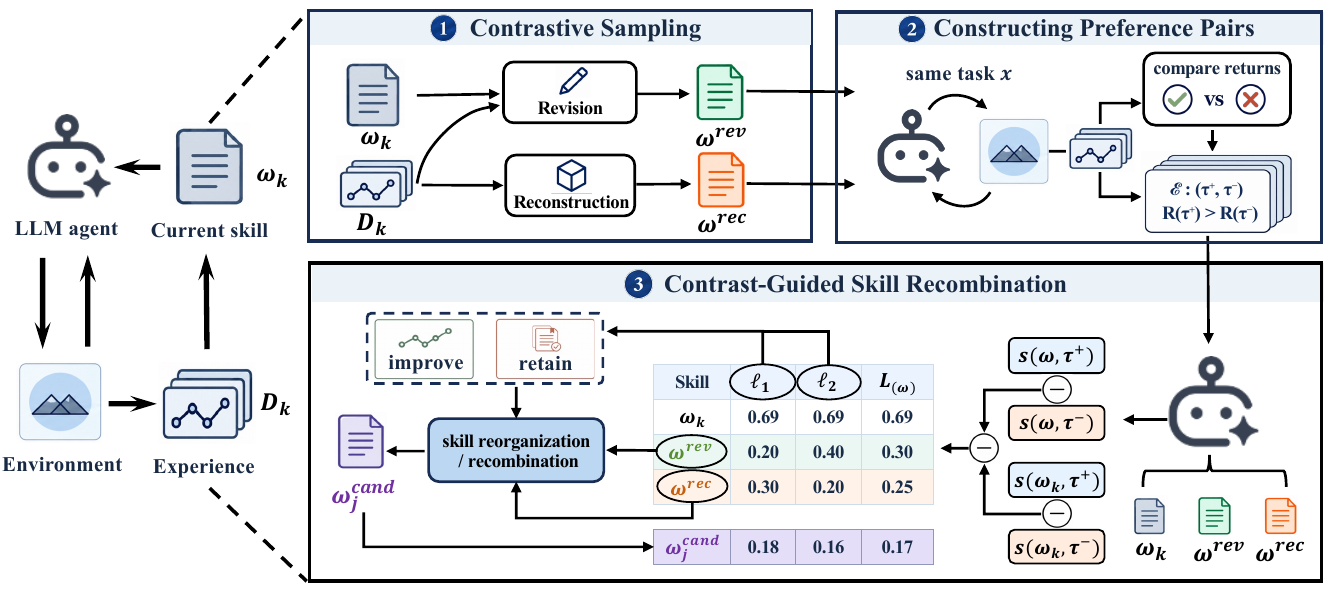}
    \caption{Overview of Skill-CoE. (1) Contrastive Sampling: revise $\omega_k$ and reconstruct from $\mathcal D_k$, yielding $\omega^{\mathrm{rev}}$ and $\omega^{\mathrm{rec}}$. (2) Constructing Preference Pairs: compare returns on shared tasks to form $\mathcal E_k$. (3) Contrast-Guided Skill Recombination: preference losses identify complementary behaviors and guide $\omega^{\mathrm{cand}}$ generation. The search output is used for the next task batch; validation selects the final skill version for testing (Appendix~\ref{app:A.4}).}
    \label{fig:skill-coe-method-overview}
\end{figure}

Figure~\ref{fig:skill-coe-method-overview} illustrates the three stages of Skill-CoE. First, contrastive sampling generates revised and reconstructed skills from the same experience to explore alternative update directions. Second, both skills execute the same tasks, and their returns are compared to construct trajectory preferences that capture behavioral differences. Third, contrast-guided recombination uses these preferences to identify complementary strengths and integrate them into a new skill. The executor remains frozen throughout. The complete algorithm and implementation details are provided in Appendix~\ref{app:A}.

\subsection{Contrastive Sampling}
\label{sec:4.1}

Revising the prior skill may inherit its limitations, while reconstructing from experience may lose effective procedures.
We therefore explore both update directions using the same experience:
\begin{equation}
\omega^{\mathrm{rev}}=U_{\mathrm{rev}}(\omega_k,\mathcal D_k),
\qquad
\omega^{\mathrm{rec}}=U_{\mathrm{rec}}(\mathcal D_k),
\tag{3}\label{eq:3}
\end{equation}
where $U_{\mathrm{rev}}$ revises $\omega_k$ using $\mathcal D_k$, while $U_{\mathrm{rec}}$ reconstructs a skill from $\mathcal D_k$ without access to $\omega_k$. Both use the same batch experience and skill-output format. Revision uses one generation call; reconstruction first analyzes the trajectories and then independently synthesizes a skill in a second call (Appendix~\ref{app:prompt-templates}). We then compare their executions to identify the induced behavioral changes.

\subsection{Constructing Within-Task Trajectory Preferences}
\label{sec:4.2}

Existing records capture only behaviors under $\omega_k$ and provide no outcomes for alternative procedures. We therefore execute both candidates on comparison tasks $\mathcal X_k$ under the same initial states and interaction budgets, setting $\mathcal X_k=\mathcal T_k$ in all reported experiments. Let $\tau_x(\omega)$ denote the trajectory produced by skill $\omega$, with $\tau_x(\omega_k)=\tau_{k,x}$. We construct within-task preferences based on returns:
\begin{equation}
\mathcal E_x
=\big\{(x,\tau_x(\omega),\tau_x(\omega')):
\omega,\omega'\in\{\omega_k,\omega^{\mathrm{rev}},\omega^{\mathrm{rec}}\},
R(\tau_x(\omega))>R(\tau_x(\omega'))\big\}.
\tag{4}\label{eq:4}
\end{equation}

Each pair $e=(x,\tau_e^+,\tau_e^-)$ consists of a preferred and a dispreferred trajectory. We define $\mathcal X_k^\Delta=\{x\in\mathcal X_k:|\mathcal E_x|>0\}$ and aggregate the fixed preference evidence as $\mathcal E_k=\bigcup_{x\in\mathcal X_k^\Delta}\mathcal E_x$. Comparisons against the current skill reveal potential improvements or behaviors to preserve, while candidate-to-candidate comparisons expose differences between update directions. Ties are excluded, as the preferences compare recorded trajectories rather than rank skills by expected return.

For subsequent recombination, we merge the new and existing records into $\widetilde{\mathcal D}_k$ for case retrieval. We also retain successful records from $\mathcal D_k$ as replay material $\mathcal S_k$ to preserve effective behaviors not captured by return differences (Appendix~\ref{app:A.1}).

\subsection{Contrast-Guided Skill Recombination}
\label{sec:4.3}

The lowest-loss candidate may still lack useful behaviors supported by other skills. We use aggregate loss to select a base and pairwise loss differences to guide complementary edits. For $\mathcal E_k=\varnothing$, we retain $\omega_k$; otherwise, we perform the search below, using $j$ to index attempts and omitting $k$ from the local notation.

\subsubsection{Skill Evaluation from Trajectory Preferences}
\label{sec:4.3.1}

\paragraph{Recorded-action scores.} To evaluate candidate skills without additional environment execution, we replace only the skill text and use the frozen model to score recorded actions under fixed histories. For trajectory $\tau=(z_n)_{n=1}^{T_\tau}$ on task $x$, let $\mathcal I_\tau$ contain action or code token positions. We define
\begin{equation}
s(\omega;\tau)
=\frac{1}{|\mathcal I_\tau|}
\sum_{n\in\mathcal I_\tau}
\log P_\theta(z_n\mid x,\omega,z_{<n}).
\tag{5}\label{eq:5}
\end{equation}
All candidates use identical scoring positions and recorded prefixes, including preceding actions, observations, and explanatory text. Only action or code tokens contribute to the score, focusing the comparison on execution choices.

\paragraph{Preference objective.} A single trajectory score does not express preference for higher-return behavior. We compare preferred and dispreferred scores and subtract the corresponding gap under the fixed skill $\omega_k$, so all candidates are evaluated relative to the same pre-update state. Borrowing the logistic form of DPO with scale fixed to 1, we define
\begin{equation}
\ell_e(\omega)=-\log\sigma\!\left(
[s(\omega;\tau_e^+)-s(\omega;\tau_e^-)]
-[s(\omega_k;\tau_e^+)-s(\omega_k;\tau_e^-)]
\right).
\tag{6}\label{eq:6}
\end{equation}

A positive argument to $\sigma$ indicates an increased score advantage for the preferred trajectory. The loss gives diminishing benefit to large improvements while continuing to penalize regressions. We then average within each task and across tasks so that tasks with more preference pairs do not receive greater total weight:
\begin{equation}
\mathcal L(\omega)
=\frac{1}{|\mathcal X_k^\Delta|}
\sum_{x\in\mathcal X_k^\Delta}
\frac{1}{|\mathcal E_x|}
\sum_{e\in\mathcal E_x}\ell_e(\omega).
\tag{7}\label{eq:7}
\end{equation}
The aggregate loss guides base selection and candidate acceptance, while pairwise losses guide donor and case selection. These losses measure relative action support under fixed histories and serve as search surrogates for skill text.

\subsubsection{Selecting Skills and Cases for Recombination}
\label{sec:4.3.2}

\paragraph{Recombination base.} From the initial pool $\mathcal C_1=\{\omega_k,\omega^{\mathrm{rev}},\omega^{\mathrm{rec}}\}$, we select $\omega^{\mathrm{base}}\in\arg\min_{\omega\in\mathcal C_1}\mathcal L(\omega)$. This base remains the editing starting point throughout the search, while $\omega_k$ remains the scoring reference in Equation \eqref{eq:6}.

\paragraph{Complementary donor.} A skill with higher overall loss may offer useful local advantages. For $e\in\mathcal E_x$, define $d_e(\omega)=[\ell_e(\omega^{\mathrm{base}})-\ell_e(\omega)]/(|\mathcal X_k^\Delta|\,|\mathcal E_x|)$. Positive $d_e$ favors the candidate; negative $d_e$ favors the base. We sum positive advantages to identify complementary strengths:
\begin{equation}
G(\omega)=\sum_{e\in\mathcal E_k}[d_e(\omega)]_+,
\qquad [a]_+=\max(a,0).
\tag{8}\label{eq:8}
\end{equation}
Let $\mathcal C_j$ contain the initial skills and scored candidates from earlier unsuccessful attempts. We select $\omega_j^{\mathrm{donor}}\in\arg\max_{\omega\in\mathcal C_j\setminus\{\omega^{\mathrm{base}}\}}G(\omega)$.

\paragraph{Behavioral cases.} We sample improvement pairs $\mathcal E_j^{\mathrm{improve}}$ and preservation pairs $\mathcal E_j^{\mathrm{keep}}$ from $\mathcal E_k$ with weights proportional to $[d_e(\omega_j^{\mathrm{donor}})]_+$ and $[-d_e(\omega_j^{\mathrm{donor}})]_+$, respectively. These sets capture the donor's and base's local strengths. Sampled successful replay $\mathcal S_j^{\mathrm{replay}}\subseteq\mathcal S_k$ supplies additional preservation evidence. All three sets enter behavioral analysis below. If no donor has positive $G$, improvement sampling uses the base's task-weighted pairwise losses and $\mathcal E_j^{\mathrm{keep}}=\varnothing$. Sampling details are provided in Appendix~\ref{app:A.2}.

\subsubsection{Candidate Generation and Search}
\label{sec:4.3.3}

\paragraph{Evidence-guided generation.} Following feedback-driven text optimization \citep{pryzant2023protegi}, behavioral analysis first extracts effective procedures and applicability conditions from the selected pairs and replay:
\begin{equation}
B_j=U_{\mathrm{analysis}}(\mathcal E_j^{\mathrm{improve}},\mathcal E_j^{\mathrm{keep}},\mathcal S_j^{\mathrm{replay}}).
\tag{9}\label{eq:9}
\end{equation}
Rule alignment then gives $M_j=U_{\mathrm{align}}(B_j,\omega^{\mathrm{base}},\omega_j^{\mathrm{donor}})$, mapping these findings to missing or conflicting rules and content to preserve. The donor input is omitted when unavailable.

Edit planning combines these findings and mappings with feedback from the preceding attempt: $\mathcal P_j=U_{\mathrm{plan}}(B_j,M_j,f_{j-1})$, with $f_0=\varnothing$. The resulting plan guides local edits to the fixed base:
\begin{equation}
\omega_j^{\mathrm{cand}}=\operatorname{Apply}\!\left(\omega^{\mathrm{base}},
U_{\mathrm{edit}}(\omega^{\mathrm{base}},\mathcal P_j)\right).
\tag{10}\label{eq:10}
\end{equation}
Unaddressed content is preserved. Appendix~\ref{app:A.3} details the stages and failure handling.

\paragraph{Search and update.} Candidates are scored on all fixed evidence $\mathcal E_k$. We stop at the first scored attempt $j^\star\leq J$ satisfying $\mathcal L(\omega_{j^\star}^{\mathrm{cand}})<\mathcal L(\omega^{\mathrm{base}})$; set $j^\star=\infty$ if none succeeds. The next learning skill is
\begin{equation}
\omega_{k+1}=\omega^{\mathrm{out}}=
\begin{cases}
\omega_{j^\star}^{\mathrm{cand}}, & j^\star\leq J,\\
\omega^{\mathrm{base}}, & j^\star=\infty.
\end{cases}
\tag{11}\label{eq:11}
\end{equation}
Before stopping, scored nonimproving candidates enter $\mathcal C_{j+1}$, and their edits and loss changes form $f_j$ for the next attempt. The agent continues from $\omega_{k+1}$; validation separately selects the best version for final testing (Section~\ref{sec:experimental-setup}).

\section{Experiments}
\label{sec:experiments}

\subsection{Experimental Setup}
\label{sec:experimental-setup}

\paragraph{Benchmarks and metrics.}
We evaluate on four benchmarks: \textbf{ALFWorld} \citep{shridhar2021alfworld} for household object manipulation through text actions; \textbf{AppWorld} \citep{trivedi2024appworld} for cross-application tasks using code and APIs; \textbf{ScienceWorld} \citep{wang2022scienceworld} for 30 types of interactive scientific tasks; and \textbf{SpreadsheetBench} \citep{ma2024spreadsheetbench} for real-world spreadsheet manipulation following natural-language instructions.
We report success rate (SR) on ALFWorld, ScienceWorld, and SpreadsheetBench, and average environment score (AS) on ScienceWorld. For AppWorld, we report task goal completion (TGC) and scenario goal completion (SGC), where SGC requires success on all task variants within a scenario.

\paragraph{Backbone models.}
Our main experiments use the frozen Qwen3.8-27B for task execution and external knowledge updates. Agents alternate planning, actions, and environment feedback. We additionally evaluate Skill-CoE with Qwen3.5-9B and Ministral-3-8B-Instruct to assess its effectiveness across backbone models.

\paragraph{Baselines.}
We compare Skill-CoE with three baseline groups:
\textbf{(1) Trajectory-based memory methods.}
Memory places the session history in context for in-context learning, truncating the oldest content when the context limit is exceeded. RAG retrieves snippets from past trajectories.
\textbf{(2) External knowledge update methods.}
ExpeL \citep{zhao2024expel} extracts rules from experience, while ACE \citep{zhang2026ace} updates knowledge through reflection and curation. We adapt both to batch updates while retaining their knowledge update mechanisms.
\textbf{(3) Skill optimization methods.}
SkillOpt \citep{yang2026skillopt} optimizes skill documents, while Skill-Pro \citep{mi2026skillpro} evolves a structured skill pool.
A non-learning agent with a fixed configuration (Static) serves as a reference.

\paragraph{Initialization.}
ALFWorld and AppWorld use either empty initialization or skills constructed from source tasks; ScienceWorld and SpreadsheetBench use empty initialization. We construct D1--D3 from Easy, Medium, and Hard source-task groups using the same extraction procedure and knowledge budget. Additional robustness settings use random equal-sized partitions (R1--R3) and task-scenario or task-type groups (T1--T3). Source tasks are disjoint from training, validation, and test tasks. Appendix~\ref{app:experimental-details} provides construction and split details.

\paragraph{Learning protocol.}
Training tasks are divided into five batches per epoch, with learning budgets specified in Appendix~\ref{app:learning-cost}. Within each benchmark, initialization conditions share the same training tasks and batch partitions. For all learning methods, we evaluate on a fixed validation set after each batch to select the final checkpoint, without rejecting updates. The best-validation version is frozen for testing. Tables~\ref{tab:empty-init-results}--\ref{tab:recombination-ablations} and Figure~\ref{fig:robustness} report means over three independent full learning runs from the same initialization, each with fresh experience collection and knowledge updates (randomness protocol in Appendix~\ref{app:repeated-runs}).

\subsection{Learning from Empty Skill Libraries}
\label{sec:empty-initialization}

\paragraph{Skill-CoE outperforms existing learning methods.}
Starting without pre-existing task-specific skills, Skill-CoE achieves the best task performance across all four benchmarks (Table~\ref{tab:empty-init-results}). After averaging three independent learning runs, it retains an advantage over the strongest baseline of 6.96 percentage points in ALFWorld SR, 3.17 points in AppWorld TGC, 2.78 points in ScienceWorld AS, and 6.67 points in SpreadsheetBench SR, while also leading in AppWorld SGC and ScienceWorld SR. It also uses the fewest interaction steps on AppWorld, ScienceWorld, and SpreadsheetBench. We further examine how alternative update directions, within-task preferences, and guided recombination contribute to these gains.

\begin{table}[tbp]
\centering
\caption{Test performance after learning without pre-existing skills. Scores report three-run means with SDs in subscripts; Steps report mean interaction counts. Static is a fixed reference. Bold marks the best mean in each column.}
\label{tab:empty-init-results}
\begingroup
\small
\setlength{\tabcolsep}{2.5pt}
\resizebox{\linewidth}{!}{%
\begin{tabular}{@{}lrrrrrrrrrr@{}}
\toprule
& \multicolumn{2}{c}{ALFWorld}
& \multicolumn{3}{c}{AppWorld}
& \multicolumn{3}{c}{ScienceWorld}
& \multicolumn{2}{c}{SpreadsheetBench} \\
\cmidrule(lr){2-3}
\cmidrule(lr){4-6}
\cmidrule(lr){7-9}
\cmidrule(lr){10-11}
Method
& SR $\uparrow$ & Steps $\downarrow$
& TGC $\uparrow$ & SGC $\uparrow$ & Steps $\downarrow$
& AS $\uparrow$ & SR $\uparrow$ & Steps $\downarrow$
& SR $\uparrow$ & Steps $\downarrow$ \\
\midrule

\rowcolor{gray!12}
\multicolumn{11}{l}{\textit{Non-learning baseline}} \\
Static
& 67.16 & 26.75 & 67.86 & 46.43 & 24.15 & 56.09 & 38.38 & 18.17 & 53.93 & 10.74 \\

\rowcolor{gray!12}
\multicolumn{11}{l}{\textit{Trajectory-based memory methods}} \\
Memory
& $74.38_{\scriptscriptstyle\pm 2.40}$ & $24.35$ & $73.02_{\scriptscriptstyle\pm 2.81}$ & $54.76_{\scriptscriptstyle\pm 4.12}$ & $20.50$ & $58.02_{\scriptscriptstyle\pm 1.94}$ & $40.10_{\scriptscriptstyle\pm 2.34}$ & $18.26$ & $59.52_{\scriptscriptstyle\pm 2.68}$ & $8.83$ \\
RAG
& $76.62_{\scriptscriptstyle\pm 2.15}$ & $22.92$ & $74.80_{\scriptscriptstyle\pm 2.25}$ & $57.74_{\scriptscriptstyle\pm 3.72}$ & $20.81$ & $59.53_{\scriptscriptstyle\pm 1.73}$ & $42.56_{\scriptscriptstyle\pm 2.10}$ & $16.05$ & $62.86_{\scriptscriptstyle\pm 2.14}$ & $7.95$ \\

\rowcolor{gray!12}
\multicolumn{11}{l}{\textit{External knowledge update methods}} \\
ExpeL
& $82.09_{\scriptscriptstyle\pm 1.29}$ & $22.27$ & $77.58_{\scriptscriptstyle\pm 2.41}$ & $60.12_{\scriptscriptstyle\pm 4.49}$ & $20.15$ & $66.04_{\scriptscriptstyle\pm 2.46}$ & $45.02_{\scriptscriptstyle\pm 1.48}$ & $14.34$ & $67.74_{\scriptscriptstyle\pm 1.09}$ & $8.88$ \\
ACE
& $85.07_{\scriptscriptstyle\pm 3.25}$ & $\mathbf{12.73}$ & $82.54_{\scriptscriptstyle\pm 3.49}$ & $69.64_{\scriptscriptstyle\pm 4.72}$ & $13.66$ & $74.60_{\scriptscriptstyle\pm 2.29}$ & $56.95_{\scriptscriptstyle\pm 2.72}$ & $14.66$ & $68.10_{\scriptscriptstyle\pm 3.30}$ & $7.18$ \\

\rowcolor{gray!12}
\multicolumn{11}{l}{\textit{Skill optimization methods}} \\
SkillOpt
& $86.07_{\scriptscriptstyle\pm 2.62}$ & $13.81$ & $81.75_{\scriptscriptstyle\pm 1.91}$ & $68.45_{\scriptscriptstyle\pm 2.73}$ & $18.13$ & $68.74_{\scriptscriptstyle\pm 1.20}$ & $50.92_{\scriptscriptstyle\pm 2.58}$ & $13.45$ & $74.40_{\scriptscriptstyle\pm 3.85}$ & $7.82$ \\
Skill-Pro
& $85.82_{\scriptscriptstyle\pm 3.42}$ & $18.95$ & $77.78_{\scriptscriptstyle\pm 3.38}$ & $62.50_{\scriptscriptstyle\pm 4.72}$ & $19.74$ & $63.18_{\scriptscriptstyle\pm 2.82}$ & $45.51_{\scriptscriptstyle\pm 3.70}$ & $18.05$ & $73.21_{\scriptscriptstyle\pm 2.23}$ & $8.12$ \\

\midrule
Skill-CoE
& $\mathbf{93.03}_{\scriptscriptstyle\pm 1.88}$ & $14.05$ & $\mathbf{85.71}_{\scriptscriptstyle\pm 2.06}$ & $\mathbf{73.81}_{\scriptscriptstyle\pm 2.73}$ & $\mathbf{12.19}$ & $\mathbf{77.38}_{\scriptscriptstyle\pm 2.95}$ & $\mathbf{59.41}_{\scriptscriptstyle\pm 3.63}$ & $\mathbf{13.29}$ & $\mathbf{81.07}_{\scriptscriptstyle\pm 1.86}$ & $\mathbf{6.78}$ \\
\bottomrule
\end{tabular}%
}
\endgroup
\end{table}

\subsection{Sensitivity to Skill Initialization}
\label{sec:initialization-sensitivity}

\paragraph{Skill-CoE learns robustly across initial skills.}
To assess sensitivity to initial skills, we compare learning gains across three initial skill configurations while keeping subsequent training tasks fixed (Table~\ref{tab:initialization-results}). Existing methods exhibit unstable gains: SkillOpt improves by 4.37 points under D1 on AppWorld but regresses by 4.56 points under D2. Averaged over three independent learning runs, Skill-CoE retains positive gains and the highest final performance in all six conditions, with the largest mean gains of 6.55 points on ALFWorld and 3.57 on AppWorld. These results demonstrate that Skill-CoE learns robustly from subsequent experience across different initial skills. We further evaluate recovery from misleading initial skills and performance over longer learning horizons in Appendices~\ref{app:misleading-initialization} and~\ref{app:longer-horizons}.

\begin{table}[tbp]
\centering
\caption{Final performance (\%) and learning gains ($\Delta$, percentage points) across initial skills. Values are means over three independent learning runs. Mean $\Delta$ averages gains over D1--D3. Bold marks the best means, including ties. Standard deviations are reported in Appendix~\ref{app:repeated-runs}.}
\label{tab:initialization-results}
\begingroup
\setlength{\tabcolsep}{3pt}
\resizebox{\linewidth}{!}{%
\begin{tabular}{@{}lrrrrrrrrrrrrrr@{}}
\toprule
& \multicolumn{7}{c}{ALFWorld}
& \multicolumn{7}{c}{AppWorld} \\
\cmidrule(lr){2-8}
\cmidrule(lr){9-15}
Method
& \multicolumn{2}{c}{D1}
& \multicolumn{2}{c}{D2}
& \multicolumn{2}{c}{D3}
& Mean $\Delta$
& \multicolumn{2}{c}{D1}
& \multicolumn{2}{c}{D2}
& \multicolumn{2}{c}{D3}
& Mean $\Delta$ \\
\cmidrule(lr){2-3}
\cmidrule(lr){4-5}
\cmidrule(lr){6-7}
\cmidrule(lr){9-10}
\cmidrule(lr){11-12}
\cmidrule(lr){13-14}
& SR & $\Delta$
& SR & $\Delta$
& SR & $\Delta$
&
& TGC & $\Delta$
& TGC & $\Delta$
& TGC & $\Delta$
& \\
\midrule
ExpeL
& 87.31 & $+2.24$ & 78.36 & $-1.49$ & 81.34 & $+2.99$ & $+1.24$ & 80.56 & $\mathbf{+6.75}$ & 78.17 & $+1.98$ & 78.77 & $+0.20$ & $+2.98$ \\

ACE
& 86.57 & $+0.75$ & 79.85 & $+5.97$ & 84.83 & $+4.23$ & $+3.65$ & 79.76 & $+1.79$ & 75.99 & $-0.79$ & 82.14 & $+3.57$ & $+1.52$ \\

SkillOpt
& 88.56 & $+3.48$ & 83.83 & $+4.73$ & 82.09 & $+3.73$ & $+3.98$ & 81.15 & $+4.37$ & 75.20 & $-4.56$ & 83.53 & $+3.77$ & $+1.19$ \\

Skill-Pro
& 85.82 & $+2.24$ & 80.60 & $+2.99$ & 73.88 & $-1.49$ & $+1.24$ & 80.16 & $+1.59$ & 79.56 & $+0.99$ & 78.37 & $+2.78$ & $+1.79$ \\

\midrule
Skill-CoE
& $\mathbf{91.29}$ & $\mathbf{+5.47}$ & $\mathbf{88.31}$ & $\mathbf{+6.22}$ & $\mathbf{90.05}$ & $\mathbf{+7.96}$ & $\mathbf{+6.55}$ & $\mathbf{81.55}$ & $+2.98$ & $\mathbf{80.36}$ & $\mathbf{+2.38}$ & $\mathbf{86.31}$ & $\mathbf{+5.36}$ & $\mathbf{+3.57}$ \\
\bottomrule
\end{tabular}%
}
\endgroup
\end{table}

\subsection{Ablation Study}
\label{sec:component-ablations}

\begin{table}[tbp]
\centering
\begingroup
\setlength{\abovecaptionskip}{0pt}
\setlength{\belowcaptionskip}{2pt}
\begin{minipage}[t]{0.49\textwidth}
\vspace{0pt}
\centering
\caption{Ablation study. Blue subscripts show drops from Skill-CoE in points; SDs are in Appendix~\ref{app:repeated-runs}.}
\label{tab:component-ablations}
\end{minipage}\hfill
\begin{minipage}[t]{0.49\textwidth}
\vspace{0pt}
\centering
\caption{Recombination ablations. Blue subscripts show drops from Skill-CoE in Table~\ref{tab:component-ablations}; SDs are in Appendix~\ref{app:repeated-runs}.}
\label{tab:recombination-ablations}
\end{minipage}
\par\nointerlineskip
\small
\setlength{\tabcolsep}{2pt}
\renewcommand{\arraystretch}{1.0}
\begin{minipage}[t]{0.49\textwidth}
\vspace{0pt}
\centering
\begin{tabular*}{\linewidth}{@{\extracolsep{\fill}}lrrr@{}}
\toprule
& ALFWorld & \multicolumn{2}{c}{AppWorld} \\
\cmidrule(lr){2-2}\cmidrule(lr){3-4}
Method & SR & TGC & SGC \\
\midrule
Skill-CoE & $\mathbf{93.03}$ & $\mathbf{85.71}$ & $\mathbf{73.81}$ \\
DR & $84.58_{\textcolor{blue}{-8.46}}$ & $80.75_{\textcolor{blue}{-4.96}}$ & $66.07_{\textcolor{blue}{-7.74}}$ \\
UP & $87.81_{\textcolor{blue}{-5.22}}$ & $79.17_{\textcolor{blue}{-6.55}}$ & $63.10_{\textcolor{blue}{-10.71}}$ \\
NR & $83.58_{\textcolor{blue}{-9.45}}$ & $77.58_{\textcolor{blue}{-8.13}}$ & $61.90_{\textcolor{blue}{-11.90}}$ \\
\bottomrule
\end{tabular*}
\end{minipage}\hfill
\begin{minipage}[t]{0.49\textwidth}
\vspace{0pt}
\centering
\begin{tabular*}{\linewidth}{@{\extracolsep{\fill}}lrrr@{}}
\toprule
& ALFWorld & \multicolumn{2}{c}{AppWorld} \\
\cmidrule(lr){2-2}\cmidrule(lr){3-4}
Method & SR & TGC & SGC \\
\midrule
SR & $85.57_{\textcolor{blue}{-7.46}}$ & $78.37_{\textcolor{blue}{-7.34}}$ & $67.86_{\textcolor{blue}{-5.95}}$ \\
RR & $86.07_{\textcolor{blue}{-6.97}}$ & $80.16_{\textcolor{blue}{-5.56}}$ & $65.48_{\textcolor{blue}{-8.33}}$ \\
WR & $90.30_{\textcolor{blue}{-2.74}}$ & $81.55_{\textcolor{blue}{-4.17}}$ & $70.24_{\textcolor{blue}{-3.57}}$ \\
SG & $87.81_{\textcolor{blue}{-5.22}}$ & $82.74_{\textcolor{blue}{-2.98}}$ & $64.29_{\textcolor{blue}{-9.52}}$ \\
\bottomrule
\end{tabular*}
\end{minipage}
\endgroup
\end{table}

\paragraph{Core components.}
Our ablation study reveals complementary contributions of Skill-CoE's core components (Table~\ref{tab:component-ablations}). NR (no recombination) directly uses the lowest-loss skill among the existing, revised, and reconstructed skills. It causes the largest performance drop on both benchmarks, highlighting the benefit of recombination beyond loss-based selection. DR (double revision), which replaces independent synthesis with revision after the same trajectory-analysis stage, and UP (unpaired outcomes), which replaces paired scoring and behavioral feedback with a single-trajectory objective and individual outcome feedback, both reduce performance. These results support complementary roles for generating useful alternatives, constructing relative evidence, and recombining skills.

\paragraph{Recombination design.}
We further examine how skills and behavioral evidence are selected and used during recombination (Table~\ref{tab:recombination-ablations}; variants in Appendix~\ref{app:ablation-variants}). SR (simplified recombination) fixes the base and donor roles, samples cases uniformly, and directly generates local edits. Its ALFWorld SR and AppWorld TGC fall by 7.46 and 7.34 points, respectively, showing the benefit of the full mechanism over this simpler alternative. RR (random recombination) retains staged generation but randomizes base, donor, and case selection. Its lower performance supports targeted selection of recombination materials. WR (without replay) yields lower performance even though improvement and preservation pairs remain available. This supports the contribution of successful behaviors omitted by preference pairs when returns tie. Finally, SG (single-stage generation) retains the original skill and case selection but passes these materials directly to the editor. Its lower performance supports the intermediate analysis, rule alignment, and planning used to translate behavioral evidence into local edits. An additional validation-based update acceptance rule does not improve mean test performance on either benchmark (Appendix~\ref{app:validation-gate}).

\subsection{Skill Evolution Analysis}
\label{sec:skill-evolution-analysis}

\begin{figure}[tbp]
\centering
\begin{minipage}[t]{0.49\textwidth}
\vspace{0pt}
\centering
\captionsetup{type=figure}
\setlength{\abovecaptionskip}{0pt}
\includegraphics[width=\linewidth]{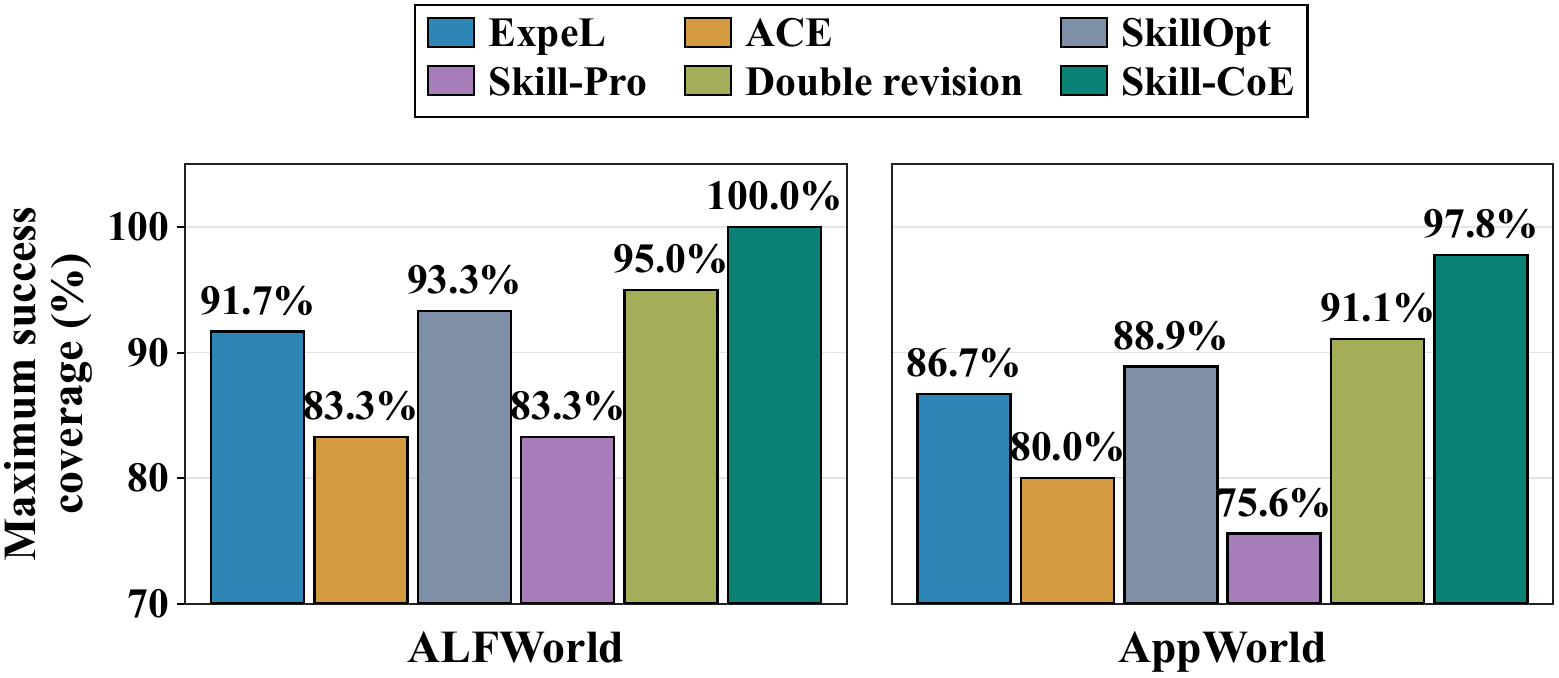}
\caption{Maximum success coverage during learning. A task is covered if any skill version succeeds at least once.}
\label{fig:max-success}
\end{minipage}\hfill
\begin{minipage}[t]{0.49\textwidth}
\vspace{0pt}
\centering
\captionsetup{type=table}
\setlength{\abovecaptionskip}{0pt}
\setlength{\belowcaptionskip}{2pt}
\caption{Preference improvement (\%) and mean execution gains (pp).}
    \label{tab:preference-improvement}
    \small
\setlength{\tabcolsep}{2pt}
\resizebox{\linewidth}{!}{%
    \begin{tabular}{@{}lrrrr@{}}
    \toprule
    & \multicolumn{2}{c}{ALFWorld}
    & \multicolumn{2}{c}{AppWorld} \\
    \cmidrule(lr){2-3}
    \cmidrule(lr){4-5}
    Method
    & Avg. $\uparrow$ & Consist. $\uparrow$
    & Avg. $\uparrow$ & Consist. $\uparrow$ \\
    \midrule
    Skill-CoE
    & \textbf{66.25} & \textbf{34.6}
    & \textbf{59.72} & \textbf{29.2} \\
    RR
    & 43.75 & 12.5
    & 25.00 & 0.0 \\
    \midrule
    Sampling
    & \multicolumn{2}{c}{$\Delta$SR (pp) $\uparrow$}
    & \multicolumn{2}{c}{$\Delta$TGC (pp) $\uparrow$} \\
    Preference-guided
    & \multicolumn{2}{c}{\textbf{+5.19}}
    & \multicolumn{2}{c}{\textbf{+3.59}} \\
    Uniform
    & \multicolumn{2}{c}{+3.00}
    & \multicolumn{2}{c}{+1.72} \\
    \bottomrule
    \end{tabular}%
}
\end{minipage}
\end{figure}

\textbf{Contrastive sampling broadens access to successful experience.}
To examine how contrastive sampling expands learning opportunities, we compare success coverage across methods (Figure~\ref{fig:max-success}). Skill-CoE achieves the highest coverage on both benchmarks, reaching 100.0\% on ALFWorld and 97.8\% on AppWorld, versus 95.0\% and 91.1\% for double revision. The two methods use the same candidate count and generation stages (Appendix~\ref{app:ablation-variants}), supporting the contribution of distinct update directions. Independent reconstruction explores procedures beyond the existing skill, broadening the successful experience available for subsequent learning.

\begingroup
\setlength{\columnsep}{6pt}
\setlength{\intextsep}{4pt}
\begin{wrapfigure}{r}{0.58\textwidth}
    \centering
    \setlength{\abovecaptionskip}{0pt}
    \includegraphics[width=\linewidth]{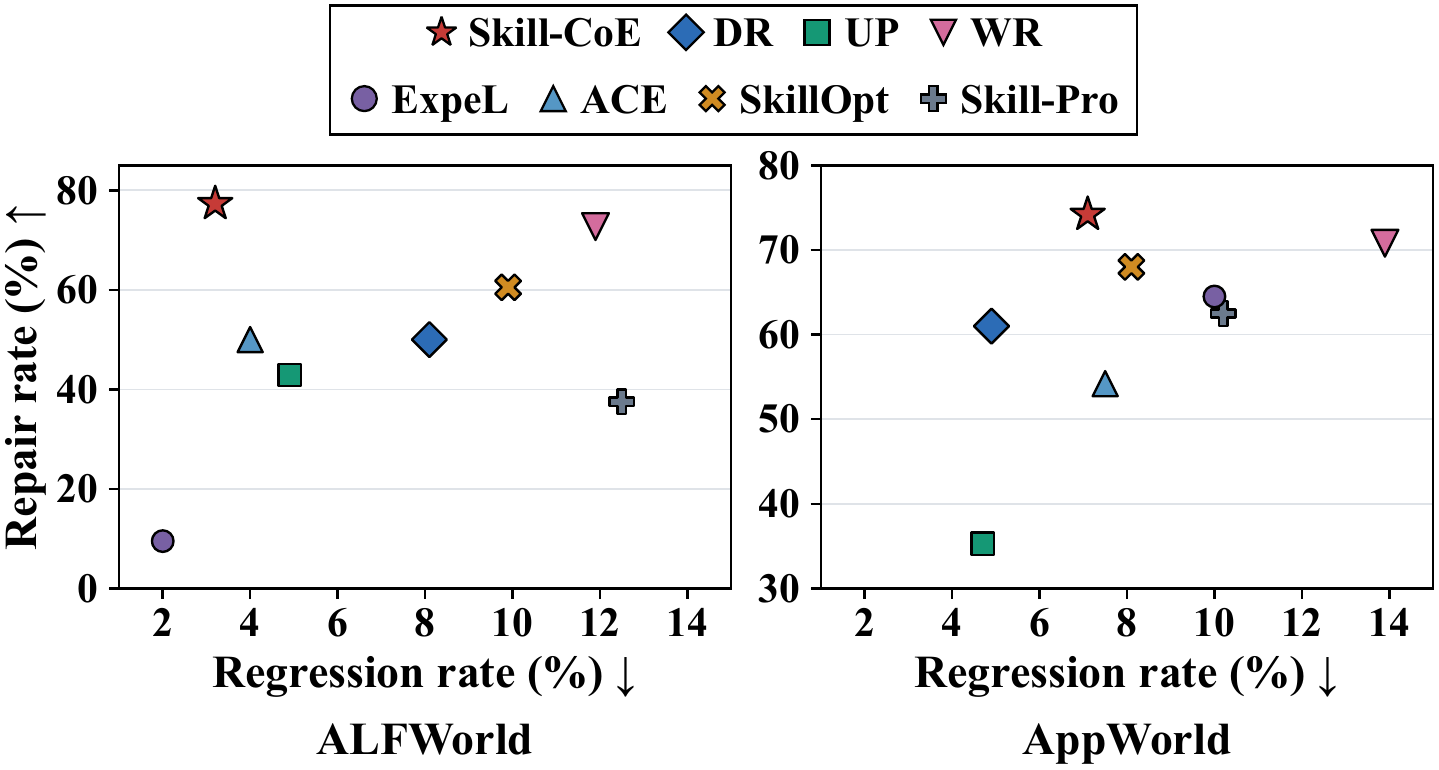}
    \caption{Repair versus regression on fixed validation tasks during skill updates; higher repair and lower regression are preferable.}
    \label{fig:repair-regression}
\end{wrapfigure}

\textbf{Within-task preferences promote corrective updates.}
To understand the role of paired feedback, we examine how skill updates repair failures and introduce regressions (Figure~\ref{fig:repair-regression}; metric definitions in Appendix~\ref{app:process-statistics}). Skill-CoE achieves the highest repair rates, reaching 77.3\% on ALFWorld and 74.2\% on AppWorld. Replacing paired scoring and behavioral feedback with their single-trajectory counterparts (UP) substantially reduces repair on both benchmarks. Regression also increases on ALFWorld, while its decrease on AppWorld accompanies much weaker repair. Removing successful replay (WR) increases regression on both benchmarks. These results support complementary roles for within-task preferences in correcting failed behavior and successful replay in preserving effective behavior.

\endgroup

\textbf{Contrast-guided recombination directs skill improvement.}
We examine preference progress and execution gains (Table~\ref{tab:preference-improvement}). Avg.\ measures the weighted fraction of pairs whose loss decreases between consecutive candidates; Consist.\ requires this decrease at both transitions. Among batches producing three scorable candidates across three full learning runs, Skill-CoE exceeds RR on both measures. To connect preference guidance with execution, we compare loss-weighted and uniform case sampling while fixing the base, donor, case counts, replay, and generation configuration. We evaluate every generated edit on the fixed validation sets. Preference guidance increases mean gains over the base by 2.19 points in ALFWorld SR and 1.87 in AppWorld TGC relative to uniform sampling (Appendix~\ref{app:preference-improvement}). These results suggest that preference differences help select informative evidence for skill editing. Emphasizing the donor's local advantages and the base's strengths gives recombination clearer guidance on which procedures to incorporate and which behaviors to preserve.

\subsection{Robustness Analysis}
\label{sec:robustness}

\begin{figure}[tbp]
    \centering
    \includegraphics[width=\linewidth]{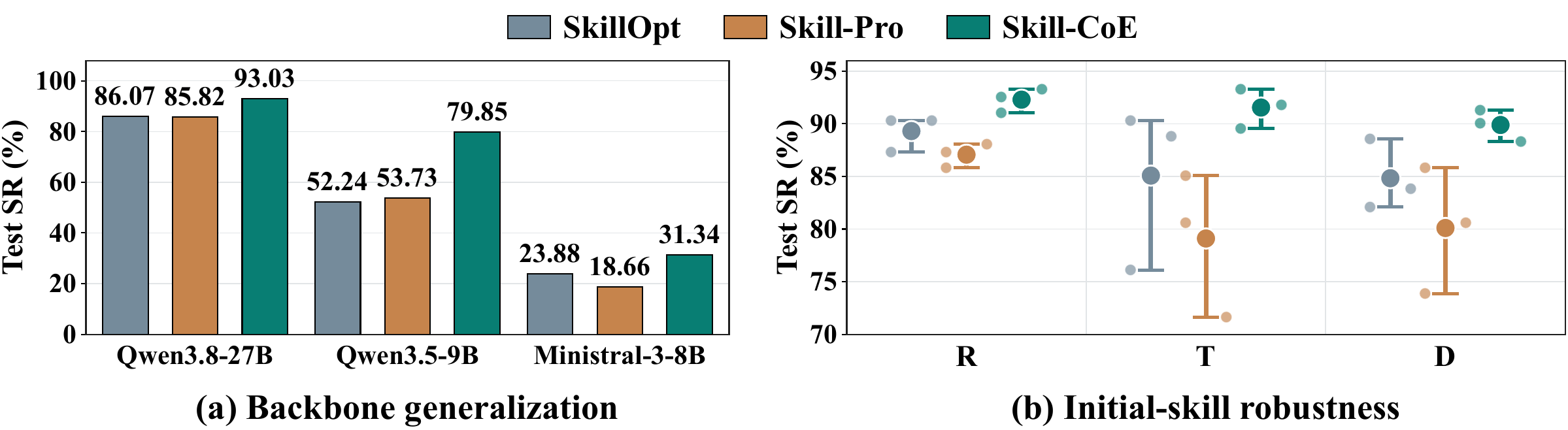}
    \caption{Robustness on ALFWorld across (a) backbone models and (b) initial-skill construction schemes, using three-run means. In (b), small dots denote configuration means, large dots their average, and bars their minimum--maximum ranges. R, T, and D denote random, task-type, and difficulty-based grouping, respectively, with three configurations per scheme.}
    \label{fig:robustness}
\end{figure}

\paragraph{Robustness across backbone models.}
Skill-CoE outperforms both baselines in mean performance across all three backbones, with a particularly large advantage on Qwen3.5-9B (Figure~\ref{fig:robustness}a). Absolute performance remains low on Ministral-3-8B-Instruct, indicating that effective skill evolution still depends on sufficient task execution and skill updating capabilities.

\paragraph{Robustness to initial-skill construction.}
To test whether Skill-CoE depends on an initialization scheme, we construct initial skills through random, task-type, and difficulty-based grouping (Figure~\ref{fig:robustness}b). Skill-CoE achieves higher mean performance, narrow performance ranges, and strong results even under the worst configuration within each scheme. These results extend the initialization study in Section~\ref{sec:initialization-sensitivity} and support robust learning across construction schemes.

\subsection{Computational Cost Analysis}
\label{sec:learning-cost}

\begin{figure}[tbp]
\centering
\begin{minipage}[t]{0.50\textwidth}
\vspace{0pt}\centering
\captionsetup{type=table,skip=3pt}
\caption{Learning tokens (M). Main values show input tokens; blue subscripts show output tokens. Rollouts count executed training trajectories.}
\label{tab:learning-cost}
\small
\setlength{\tabcolsep}{1.5pt}
\renewcommand{\arraystretch}{0.95}
\newcommand{\tokcost}[2]{#1\raisebox{-1.6pt}{\fontsize{6}{6}\selectfont\textcolor{blue}{#2}}}
\newcommand{\benchhead}[2]{{\fontsize{7.5}{8.5}\selectfont\shortstack{#1\\#2}}}
\begin{tabular*}{\linewidth}{@{\extracolsep{\fill}}lrrrr@{}}
\toprule
Benchmark & \multicolumn{1}{c}{\benchhead{ALF}{World}} & \multicolumn{1}{c}{\benchhead{App}{World}} & \multicolumn{1}{c}{\benchhead{Science}{World}} & \multicolumn{1}{c}{\benchhead{Spreadsheet}{Bench}}\\[-1pt]
\cmidrule(lr){2-2}\cmidrule(lr){3-3}\cmidrule(lr){4-4}\cmidrule(lr){5-5}
Rollouts & \multicolumn{1}{c}{180} & \multicolumn{1}{c}{135} & \multicolumn{1}{c}{180} & \multicolumn{1}{c}{240}\\[-1pt]
\midrule
Method & \multicolumn{1}{c}{\tokcost{In}{Out}} & \multicolumn{1}{c}{\tokcost{In}{Out}} & \multicolumn{1}{c}{\tokcost{In}{Out}} & \multicolumn{1}{c}{\tokcost{In}{Out}}\\
\midrule
\rule[-2.5pt]{0pt}{12pt}ExpeL & \tokcost{12.64}{0.149} & \tokcost{10.92}{0.305} & \tokcost{12.28}{0.295} & \tokcost{19.84}{0.977} \\
\rule[-2.5pt]{0pt}{12pt}ACE & \tokcost{15.95}{0.372} & \tokcost{17.70}{0.397} & \tokcost{16.03}{0.356} & \tokcost{20.41}{1.504} \\
\rule[-2.5pt]{0pt}{12pt}SkillOpt & \tokcost{15.89}{0.229} & \tokcost{19.63}{0.498} & \tokcost{16.09}{0.263} & \tokcost{19.26}{0.968} \\
\rule[-2.5pt]{0pt}{12pt}Skill-Pro & \tokcost{18.44}{0.197} & \tokcost{29.98}{0.318} & \tokcost{16.60}{0.263} & \tokcost{23.97}{0.937} \\
\midrule
\rule[-2.5pt]{0pt}{12pt}\textbf{Skill-CoE} & \tokcost{21.87}{0.283} & \tokcost{28.85}{0.409} & \tokcost{18.64}{0.325} & \tokcost{25.94}{1.234} \\
\bottomrule
\end{tabular*}
\end{minipage}\hfill
\begin{minipage}[t]{0.48\textwidth}
\vspace{0pt}\centering
\captionsetup{type=figure,skip=1pt}
\includegraphics[width=\linewidth]{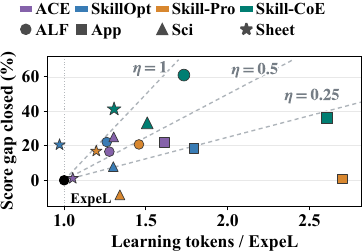}
\caption{Cost and gain vs. ExpeL. Dashed rays show equal gain per extra token.}
\label{fig:learning-cost}
\end{minipage}
\end{figure}

\paragraph{Skill-CoE achieves a favorable cost--performance trade-off.}
We compare learning tokens under matched training rollout budgets (Table~\ref{tab:learning-cost}). Counts cover training interactions and knowledge updates, including probability scoring and retries, and exclude validation and test evaluation. Skill-CoE incurs additional token cost: its consumption is 1.09--1.19$\times$ that of Skill-Pro on ALFWorld, ScienceWorld, and SpreadsheetBench, and slightly lower on AppWorld. Appendix~\ref{app:learning-cost} also reports LLM call counts.
To examine whether this additional cost brings corresponding benefits, we relate token consumption to the fraction of ExpeL's remaining score gap closed (Figure~\ref{fig:learning-cost}; normalization details in Appendix~\ref{app:learning-cost}). Skill-CoE achieves the largest gap reduction across all four benchmarks, with consistently higher gains per additional token than Skill-Pro. Its cost--gain slopes are also close to those of SkillOpt on ALFWorld and AppWorld, while reaching higher final performance. These results suggest that the additional computation devoted to alternative skill exploration and guided recombination yields stronger learning outcomes at a competitive cost.

\section{Related Work}
\label{sec:related-work}

\paragraph{Continual learning through external knowledge.}
LLM agents can learn from interaction by updating external knowledge while keeping model parameters frozen. Reflexion \citep{shinn2023reflexion} stores verbal reflections to guide subsequent attempts, while ExpeL \citep{zhao2024expel} extracts reusable insights from experience. Beyond reflective memory, Voyager \citep{wang2023voyager} accumulates executable skills, and Agent Workflow Memory \citep{wang2025awm} induces reusable workflows. More recent methods improve how experience is organized and updated \citep{chhikara2025mem0,suzgun2026dynamiccheatsheet}. ACE \citep{zhang2026ace} maintains evolving playbooks through structured incremental updates, while ReasoningBank \citep{ouyang2026reasoningbank} distills generalizable strategies from successful and failed trajectories. Skill-Pro \citep{mi2026skillpro} and SkillOpt \citep{yang2026skillopt} further treat reusable skills as explicit optimization targets. Despite these advances, existing methods do not ensure robust learning across different initial skills, as our experiments demonstrate. We study this sensitivity and explore alternative update directions to broaden the behavioral evidence available for skill evolution.

\paragraph{Policy and preference optimization.}
Another line of work improves agent behavior by updating model parameters from reward signals or preference feedback \citep{christiano2017preferences,meng2024simpo}. Proximal Policy Optimization (PPO) \citep{schulman2017ppo} uses a clipped surrogate objective to constrain large policy updates and has been widely adopted for language-model alignment through reinforcement learning from human feedback \citep{stiennon2020summarize,ouyang2022instructgpt}. Direct Preference Optimization (DPO) \citep{rafailov2023dpo} instead learns directly from preference pairs through a reference-relative objective, avoiding both a separately trained reward model and the reinforcement learning stage. These optimization principles have also inspired external skill learning. Skill-Pro \citep{mi2026skillpro} combines semantic candidate generation with a PPO-inspired verification mechanism. Our approach draws on DPO's pairwise, fixed-reference formulation, but optimizes discrete skill text with a frozen executor, making its gradient-based parameter updates inapplicable. We instead evaluate recorded actions under candidate skills relative to the current skill and use pairwise loss differences to guide targeted textual recombination.

\section{Conclusion}
We presented Skill-CoE, a framework for robust continual skill evolution in LLM agents with frozen parameters. By combining revision with independent reconstruction and guiding their recombination through within-task trajectory preferences, Skill-CoE explores alternative update directions while preserving effective behaviors. Experiments on ALFWorld, AppWorld, ScienceWorld, and SpreadsheetBench show consistent improvements from empty initialization and robust gains across initial skills. Ablations and process analyses demonstrate the complementary roles of broader success coverage, paired feedback, and contrast-guided recombination. These results establish external skill evolution as a promising approach to continual agent learning. Future work may extend Skill-CoE to longer learning horizons and diverse interactive environments.

\section*{GenAI Usage Disclosure}
The authors used Generative AI (GenAI) tools solely for the purpose of
correcting minor grammatical errors in the manuscript. No part of the research process---including
problem formulation, data analysis, model design, coding, experimentation, or interpretation of
results---was conducted using GenAI tools. In addition, no GenAI assistance was used in the actual
writing or generation of content for this paper, aside from grammar refinement.

\section*{Ethics Statement}
This work studies continual skill evolution for LLM agents through external procedural knowledge, without modifying the underlying model parameters. Our experiments are conducted on established interactive benchmarks and do not involve sensitive attributes or personally identifiable information. While improved agent learning may inherit risks associated with the underlying LLMs and deployment environments, our work does not introduce mechanisms specifically intended for harmful applications. We follow the ICLR Code of Ethics throughout this work.

\section*{Reproducibility Statement}
We provide detailed descriptions of the Skill-CoE framework, complete update algorithm, and experimental protocol to support reproducibility. We also provide the complete implementation code at \CodeLink. The appendices report implementation details, skill construction and initialization procedures, task splits, ablation variants, and other experimental settings. Together, these resources facilitate reproduction of the reported results and further research.

\bibliographystyle{plainnat}
\bibliography{skill_coe}

\clearpage
\appendix
\section{Implementation Details and Complete Update Procedure}
\label{app:A}

\subsection{Generation, Records, and Scoring}
\label{app:A.1}

\paragraph{Candidate generation.} Both generation paths use the same task descriptions and skill-output format. Revision compares the existing skill with successful and failed executions to retain useful practices and revise omissions, ambiguities, or inapplicable conditions, steps, and constraints. Reconstruction infers reusable procedures from successes and applicability boundaries or practices to avoid from failures. It receives neither the existing skill text nor direct quotations of it, nor the analysis or output of the revision call. Both paths produce complete skills.

\paragraph{Augmented experience.} For each comparison task, the existing record is reused and only the two candidates are executed:
\begin{equation}
\begin{aligned}
\tau_x(\omega_k)&=\tau_{k,x},\qquad x\in\mathcal X_k,\\
\tau_x(\omega)&\sim\pi_\theta(\cdot\mid x,\omega),
\qquad x\in\mathcal X_k,\quad\omega\in\{\omega^{\mathrm{rev}},\omega^{\mathrm{rec}}\},\\
\widetilde{\mathcal D}_k
&=\mathcal D_k\cup
\big\{(x,\tau_x(\omega),R(\tau_x(\omega))):
x\in\mathcal X_k,\ \omega\in\{\omega^{\mathrm{rev}},\omega^{\mathrm{rec}}\}\big\}.
\end{aligned}
\tag{A1}\label{eq:A1}
\end{equation}

Subsequent stages retrieve tasks, trajectories, and returns associated with selected cases from $\widetilde{\mathcal D}_k$.

\paragraph{Successful replay.} Preference pairs omit tied returns. For example, when all three skills succeed with the same return, no pair is formed even though the existing behavior may be worth preserving. We sample $\mathcal S_k$ by task from successful records generated by the existing skill in $\mathcal D_k$, using the environment's success criterion. Replay supplies behavioral material for generation and does not enter the preference loss. If $\mathcal E_k=\varnothing$, the update returns $\omega_{k+1}=\omega_k$ without entering the search.

\paragraph{Execution records.} Candidates use the same task initial states, task descriptions, history-retention procedure, and interaction-step limits as the existing records. The existing skill is not re-executed solely to construct preferences. Each record carries task and source identifiers. Even if different sources produce identical text, the identity of each execution record is retained. Matching execution conditions cannot eliminate randomness from model generation or environment changes.

\paragraph{Probability computation.} Equation \eqref{eq:5} requires $|\mathcal I_\tau|>0$ and scores only action or code tokens. Scoring replaces only the skill text while keeping the task description and preceding record fixed. If the input exceeds the model's context limit, the same history-retention and truncation procedure is used for all skills. The conditioning context contains neither the current token nor future information. Reference scores for the existing skill can be cached.

\paragraph{Surrogate objective.} For a given preference pair, the argument to $\sigma$ in Equation \eqref{eq:6} subtracts the same reference value for every candidate. This does not change the ordering of candidate score differences on that pair, but it affects their aggregation across pairs through the nonlinear loss in Equation \eqref{eq:6}. Mean action log-probability is not the probability of a complete trajectory, and a fixed recorded history may differ from the history a candidate would actually visit. The objective is therefore not equivalent to standard DPO optimization and does not guarantee a higher actual return.

\paragraph{Reference baseline and loss properties.}
For fixed, nonempty preference evidence $\mathcal E_k$, define the change in
the preferred--dispreferred score gap relative to the existing skill as
\[
m_e(\omega)
=\big[s(\omega;\tau_e^+)-s(\omega;\tau_e^-)\big]
-\big[s(\omega_k;\tau_e^+)-s(\omega_k;\tau_e^-)\big].
\]
Equation~\eqref{eq:6} can then be written as
$\ell_e(\omega)=\log(1+\exp[-m_e(\omega)])$.
Since $m_e(\omega_k)=0$ for every pair and the task-balanced weights in
Equation~\eqref{eq:7} sum to one, the reference has a fixed baseline:
\[
\ell_e(\omega_k)=\log 2,
\qquad \mathcal L(\omega_k)=\log 2,
\qquad
\ell_e(\omega)<\log 2\ \Longleftrightarrow\ m_e(\omega)>0.
\]
Thus, a pairwise loss below $\log 2$ indicates stronger relative support for
the preferred trajectory than under the existing skill. An aggregate loss
below this baseline does not imply improvement on every pair.

Writing $\ell(m)=\log(1+\exp[-m])$, direct differentiation gives
\[
\ell'(m)=-\sigma(-m),
\qquad
\ell''(m)=\sigma(m)\sigma(-m)>0
\quad\text{for finite }m.
\]
The loss is strictly decreasing and convex in the relative margin: increasing
the margin reduces the loss, with diminishing benefit as the margin becomes
large and positive. These are properties of the scalar scoring function,
not parameter-gradient updates or convexity guarantees for the search over
skill documents. They do not establish an improvement in actual task return.

\subsection{Sampling and Search Branches}
\label{app:A.2}

Cases are selected by relative preference scores, not trajectory provenance: the preferred trajectory need not have been generated by the donor. A scoring advantage alone does not establish a transferable rule; behavioral analysis and rule alignment assess the relevant content.

\paragraph{Local complementarity versus aggregate improvement.}
For $e\in\mathcal E_x$, let
$q_e=1/(|\mathcal X_k^\Delta|\,|\mathcal E_x|)$, so that
$d_e(\omega)=q_e[\ell_e(\omega^{\mathrm{base}})-\ell_e(\omega)]$.
Alongside the positive contribution $G(\omega)$ in Equation~\eqref{eq:8},
define the magnitude of the candidate's local disadvantages as
\[
H(\omega)=\sum_{e\in\mathcal E_k}[-d_e(\omega)]_+.
\]
Using $a=[a]_+-[-a]_+$ and the same weights as in the aggregate loss yields
\[
\begin{aligned}
G(\omega)-H(\omega)
&=\sum_{e\in\mathcal E_k}d_e(\omega)\\
&=\sum_{e\in\mathcal E_k}q_e
  [\ell_e(\omega^{\mathrm{base}})-\ell_e(\omega)]\\
&=\mathcal L(\omega^{\mathrm{base}})-\mathcal L(\omega).
\end{aligned}
\]
Consequently, a candidate can have $G(\omega)>0$ even when its aggregate loss
is no lower than that of the base; in that case $H(\omega)\geq G(\omega)$.
Its local strengths are offset by weaknesses elsewhere. This decomposition
motivates selecting a donor by its positive contribution rather than requiring
it to replace the base as a whole. Improvement cases expose those strengths,
while preservation cases identify relative weaknesses to guard against during
recombination. Neither $G$ nor this decomposition guarantees that the
corresponding behaviors can be transferred successfully through text edits.

\paragraph{Case distributions.} For a selected donor with $G(\omega_j^{\mathrm{donor}})>0$, improvement and preservation cases are drawn using
\begin{equation}
\begin{aligned}
P_j^{\mathrm{improve}}(e)
&=\frac{[d_e(\omega_j^{\mathrm{donor}})]_+}{G(\omega_j^{\mathrm{donor}})},\\
P_j^{\mathrm{keep}}(e)
&=\frac{[-d_e(\omega_j^{\mathrm{donor}})]_+}
{\sum_{h\in\mathcal E_k}[-d_h(\omega_j^{\mathrm{donor}})]_+}.
\end{aligned}
\tag{A2}\label{eq:A2}
\end{equation}

The resulting sets are $\mathcal E_j^{\mathrm{improve}}$ and $\mathcal E_j^{\mathrm{keep}}$. Replay cases $\mathcal S_j^{\mathrm{replay}}$ are sampled by task from $\mathcal S_k$.

\paragraph{Sampling budgets.} We select at most two preference pairs for improvement and at most two for preservation, plus at most two successful replay trajectories. Preference pairs from the same task are analyzed together within their respective categories. Equation \eqref{eq:A2} is used for weighted sampling without replacement; the remaining weights are renormalized after each draw. If the budget exceeds the number of positive-weight cases, all available cases are used. If the denominator of the preservation distribution is zero, set $\mathcal E_j^{\mathrm{keep}}=\varnothing$. If no successful replay case exists, set $\mathcal S_j^{\mathrm{replay}}=\varnothing$. Case sampling does not change the overall score: Equation \eqref{eq:7} always uses all fixed preference evidence.

\paragraph{Tie-breaking.} If skills tie for the lowest loss as the recombination base, prefer the existing skill and otherwise follow a fixed, predetermined order. If donor scores tie, use a fixed insertion order. A candidate with the same loss as the recombination base does not count as an improvement.

\paragraph{No-donor branch.} If the candidate pool has no other skill or all other skills have $G=0$, no donor is available for selecting complementary cases. In this case, we select cases for improvement in proportion to the recombination base's weighted loss:
\begin{equation}
P^{\mathrm{retry}}(e)
=\frac{\ell_e(\omega^{\mathrm{base}})}
{|\mathcal X_k^\Delta|\,|\mathcal E_x|\,\mathcal L(\omega^{\mathrm{base}})},
\qquad e\in\mathcal E_x.
\tag{A3}\label{eq:A3}
\end{equation}

We sample at most two improvement cases from this distribution and at most two successful replay trajectories; the preservation-case set is empty. After behavioral analysis, findings are aligned only with text units in the recombination base. The rule-alignment call omits the donor skill, and suggestions are not attributed to rules in another document. Planning, local editing, and scoring then proceed as in Section 3.3.3. If the denominator in Equation \eqref{eq:A3} is zero due to numerical underflow, sampling is uniform across tasks and then uniform within each task.

\subsection{Materials and Implementation of Staged Generation}
\label{app:A.3}

Behavioral analysis processes improvement, preservation, and replay materials separately, using execution records from which skill text and direct quotations of it have been removed. Probability scoring uses the original records. Empty material yields an empty analysis result. Behavioral findings retain case identifiers, applicability conditions, and evidence limitations; terminal success is treated as a task outcome, not causal evidence that a particular rule is effective.

Improvement cases are analyzed by comparing preferred and dispreferred trajectories in terms of action choices, execution order, and condition judgments. Preservation cases and successful replays supply behaviors and conditions to retain. Findings $B_j$ record behavioral patterns and their supporting cases. Pairs from the same task are analyzed together within each category.

To connect these findings to editable rules, each skill is partitioned into numbered, continuous text units. Rule alignment is defined as
\begin{equation}
M_j=U_{\mathrm{align}}(B_j,\omega^{\mathrm{base}},\omega_j^{\mathrm{donor}}).
\tag{A4}\label{eq:A4}
\end{equation}

$M_j$ retains necessary original text, unit and case identifiers, applicability conditions, and conflicts. It distinguishes rules present in a document from new suggestions inferred from trajectories, and identifies whether the base already contains, lacks, or conflicts with the relevant content. This material supports the plan in Section~\ref{sec:4.3.3}, which specifies edits, evidence, and preservation conditions; deferred suggestions do not become edits. The editor receives only the numbered base and the plan. In explicit form, local editing and assembly are
\begin{equation}
\begin{aligned}
\Delta_j&=U_{\mathrm{edit}}(\omega^{\mathrm{base}},\mathcal P_j),\\
\omega_j^{\mathrm{cand}}&=\operatorname{Apply}(\omega^{\mathrm{base}},\Delta_j).
\end{aligned}
\tag{A5}\label{eq:A5}
\end{equation}

\begin{table}[htbp]
\caption{Stages of skill recombination and their outputs.}
\label{tab:staged-generation}
\centering\footnotesize
\begin{tabularx}{\textwidth}{@{}p{0.18\textwidth}p{0.31\textwidth}X@{}}
\toprule
Stage & Input & Output and downstream use \\
\midrule
Behavioral analysis & Three types of selected records, analyzed separately & Behavioral findings $B_j$ for rule alignment and planning \\
Rule alignment & $B_j$ and the numbered recombination base and donor skill & Necessary original text, unit and case identifiers, applicability conditions, and conflict notes $M_j$ for planning \\
Edit planning & $B_j$, $M_j$, and feedback from the previous failed attempt & Proposed changes, supporting evidence, preservation conditions, and deferred suggestions $\mathcal P_j$ for the editor \\
Local editing & Numbered recombination base and $\mathcal P_j$ & \texttt{ADD / REPLACE / DELETE} edit blocks $\Delta_j$ for programmatic application \\
Programmatic assembly & Recombination base and $\Delta_j$ & A complete candidate for scoring, or a recorded reason if assembly fails \\
Candidate scoring & Complete candidate and fixed preference evidence & Overall loss determines search acceptance; pairwise losses guide donor selection; edits and loss changes feed back into the next planning attempt. \\
\bottomrule
\end{tabularx}
\end{table}

Each plan contains at most three text-unit edits. The program checks edit format, unit identifiers, and length constraints, and preserves the content of untouched units. These structural constraints make edit locations traceable; the candidate's behavioral effects are evaluated by subsequent scoring and actual execution.

If an attempt fails to produce a complete, scorable document, the candidate pool remains $\mathcal C_{j+1}=\mathcal C_j$, and the attempt still counts toward the generation budget $J$. Feedback $f_j$ records the attempted edit and reason for failure. For a scored candidate that does not improve, feedback records the edits and the change in overall loss relative to the recombination base. Because the loss is calculated for the complete skill, this change serves as overall feedback for subsequent planning.

\subsection{Skill Updates and Validation-Based Selection}
\label{app:A.4}

The default update sets $\omega_{k+1}=\omega^{\mathrm{out}}$. The agent uses this skill to execute the next batch $\mathcal T_{k+1}$, collect $\mathcal D_{k+1}$, and continue learning. If no preference pair is available, the current skill is retained; if no recombination attempt improves the loss, the search returns $\omega^{\mathrm{base}}$, which may differ from $\omega_k$.

After each batch, we evaluate the updated skill on a fixed validation task set $\mathcal V$. Let $R_x(\omega)$ be the measured return of skill $\omega$ on validation task $x$. Its mean validation return is
\begin{equation}
\widehat R_{\mathcal V}(\omega)
=\frac{1}{|\mathcal V|}\sum_{x\in\mathcal V}R_x(\omega).
\tag{A6}\label{eq:A6}
\end{equation}
We separately save the skill version with the highest validation return for final test evaluation. A decrease in validation return does not change $\omega_{k+1}$ or cause a return to the saved version. Validation trajectories and outcomes are not supplied to skill generation or preference scoring. Once learning is complete, the saved version is evaluated on the independent test set with its knowledge frozen.

\paragraph{Optional validation-based update acceptance.}
We additionally evaluate a variant that uses validation return to decide whether the search output becomes the next learning skill:
\begin{equation}
\omega_{k+1}
=\begin{cases}
\omega^{\mathrm{out}},
&\widehat R_{\mathcal V}(\omega^{\mathrm{out}})
>\widehat R_{\mathcal V}(\omega_k),\\
\omega_k,&\text{otherwise}.
\end{cases}
\tag{A7}\label{eq:A7}
\end{equation}
The search output and current skill are evaluated under the same task initial states and execution budget. If the output is $\omega_k$, it is retained directly. Otherwise, only a strict improvement is accepted, and validation failures are not used for further revision. Unlike final skill selection, this rule changes the skill used to collect subsequent learning experience. Equation~\eqref{eq:A7} is used only in the additional experiment in Appendix~\ref{app:validation-gate}.

\subsection{Complete Update Algorithm}
\label{app:A.5}
The complete Skill-CoE update integrates contrastive sampling, preference construction, and contrast-guided recombination. Given the current skill and interaction experience, it explores alternative updates and recombines complementary behaviors using fixed preference evidence. Algorithm~\ref{alg:skill-coe-update} returns the skill used for the next task batch. Under the default protocol, validation selects the final skill version for testing without altering these updates (Appendix~\ref{app:A.4}).

\begin{algorithm}[tbp]
\caption{Skill-CoE: contrast-guided skill evolution}
\label{alg:skill-coe-update}
\begin{algorithmic}[1]
\State \textbf{Input:} Current skill $\omega_k$, experience $\mathcal D_k$,
comparison tasks $\mathcal X_k$, and generation budget $J$.
\State \textbf{Output:} Updated skill $\omega_{k+1}$.

\Statex \hfill $\triangleright$ \textit{Contrastive sampling}
\State Generate revised skill $\omega^{\mathrm{rev}}$ and reconstructed
skill $\omega^{\mathrm{rec}}$ from $\mathcal D_k$ (Eq.~\eqref{eq:3}).

\Statex \hfill $\triangleright$ \textit{Constructing preference pairs}
\State Execute the candidates on $\mathcal X_k$ and combine their
trajectories with existing records.
\State Construct preference pairs $\mathcal E_k$ and collect
successful replay material $\mathcal S_k$.
\If{$\mathcal E_k=\varnothing$}
    \State \Return $\omega_k$.
\EndIf

\Statex \hfill $\triangleright$ \textit{Contrast-guided skill recombination}
\State Initialize $\mathcal C\gets
\{\omega_k,\omega^{\mathrm{rev}},\omega^{\mathrm{rec}}\}$
and evaluate its skills on the fixed $\mathcal E_k$.
\State Select $\omega^{\mathrm{base}}\gets
\arg\min_{\omega\in\mathcal C}\mathcal L(\omega)$.
\State $\omega^{\mathrm{out}}\gets\omega^{\mathrm{base}}$;
$f_0\gets\varnothing$.
\For{$j=1,\ldots,J$}
    \State Select a complementary donor from
    $\mathcal C\setminus\{\omega^{\mathrm{base}}\}$ using
    Eq.~\eqref{eq:8}, or use the no-donor branch.
    \State Sample improvement, preservation, and replay cases
    (Appendix~\ref{app:A.2}).
    \State Analyze cases and align rules; form an edit plan
    $\mathcal P_j$ using feedback $f_{j-1}$.
    \State Generate $\omega_j^{\mathrm{cand}}$ by editing the
    fixed $\omega^{\mathrm{base}}$ (Eq.~\eqref{eq:10}),
    and score it on $\mathcal E_k$.
    \If{generation or scoring fails}
        \State Record failure feedback $f_j$; \textbf{continue}.
    \EndIf
    \If{$\mathcal L(\omega_j^{\mathrm{cand}})
        <\mathcal L(\omega^{\mathrm{base}})$}
        \State $\omega^{\mathrm{out}}\gets\omega_j^{\mathrm{cand}}$;
        \textbf{break}.
    \EndIf
    \State $\mathcal C\gets
    \mathcal C\cup\{\omega_j^{\mathrm{cand}}\}$;
    cache losses and record edit feedback $f_j$.
\EndFor

\Statex \hfill $\triangleright$ \textit{Skill update}
\State \Return $\omega_{k+1}\gets\omega^{\mathrm{out}}$.
\end{algorithmic}
\end{algorithm}

\section{Experimental Details}
\label{app:experimental-details}

\subsection{Initial Skill Construction}
\label{app:skill-initialization}

For nonempty initialization, we reserve source tasks from the official training splits of ALFWorld and AppWorld. These tasks are used only to construct initial skill libraries and do not overlap with subsequent training, validation, or test tasks.

\paragraph{Source task groups.} In ALFWorld, we assign difficulty labels using expert reference action lengths within each task type together with LLM annotations. We form Easy, Medium, and Hard groups, each containing 12 tasks with the same task-type composition. In AppWorld, we use the official difficulty labels to form three corresponding groups of eight tasks each. These labels describe the source tasks used to construct a library.

\paragraph{Skill extraction.} The \textsc{No-Skill} agent executes each source group. We analyze successful and failed trajectories separately, then aggregate the extracted information into an initial library. Each skill contains a name, initiation conditions, an execution strategy, and termination conditions. All groups use the same execution configuration, extraction prompts, and knowledge budget: each library contains one to six skills and at most 1,800 tokens. Empty initialization supplies no preconstructed task-related skills.

\paragraph{Additional initializations.} We also construct source groups by task type or application composition and by random partitioning into equally sized groups. These additional initializations examine whether observations about sensitivity depend on grouping source tasks by difficulty.

\subsection{Task Splits and Learning Protocol}
\label{app:task-splits}

Table~\ref{tab:experimental-splits} summarizes the tasks used after initialization. Each epoch has five training batches, with epoch budgets specified in Appendix~\ref{app:learning-cost}. Source tasks are excluded from these counts and never reused for subsequent training. ALFWorld and AppWorld use identical subsequent task sets, batch partitions, and initial execution orders across initialization conditions. Following Section~\ref{sec:experimental-setup}, learning methods are evaluated on the fixed validation set after each batch and continue from their current knowledge. The best-validation version is saved separately within each run and frozen for test evaluation.

\begin{table}[tbp]
\centering
\caption{Task counts for continual learning and evaluation. AppWorld uses the test-normal split. Source tasks for initial skill construction are excluded.}
\label{tab:experimental-splits}
\begin{tabular}{lrrrr}
\toprule
Benchmark & Training & Per batch & Validation & Test \\
\midrule
ALFWorld & 60 & 12 & 60 & 134 \\
AppWorld & 45 & 9 & 57 & 168 \\
ScienceWorld & 60 & 12 & 60 & 271 \\
SpreadsheetBench & 80 & 16 & 40 & 280 \\
\bottomrule
\end{tabular}
\end{table}

For ScienceWorld, we randomly select two instances per task type from each of the official training and validation splits, yielding 60 tasks in each set. The training set is divided into five batches of 12 tasks. From the official test split, we select up to ten instances per type in instance-ID order, yielding 271 test tasks. ALFWorld and ScienceWorld use text environment actions, whereas AppWorld uses code execution and API calls.

\paragraph{Interaction budgets.}
ALFWorld, AppWorld, and ScienceWorld each allow at most 50 interaction steps per task, while SpreadsheetBench allows at most 30 decision rounds. All four benchmarks use a history window of the most recent 10 interaction rounds.

\paragraph{Decoding configuration.}
Task execution during training, validation, and testing uses temperature $0.7$, \texttt{top\_p} $0.8$, and a maximum of 4,096 output tokens per call. Skill candidate generation, updates, and recombination use the same sampling parameters with a maximum of 8,192 output tokens per call. Experience analysis and skill synthesis during initialization also use temperature $0.7$, \texttt{top\_p} $0.8$, and an 8,192-token output limit. These per-call output limits are separate from the skill-document budget, which is at most 1,800 tokens for the initial library (Appendix~\ref{app:skill-initialization}).

\paragraph{SpreadsheetBench.}
We use the official 400-task Verified subset of SpreadsheetBench.
We shuffle the task list using \texttt{random.Random(42)} and partition
it into training, validation, and test sets in a $2:1:7$ ratio, yielding
80, 40, and 280 tasks, respectively. Training consists of five batches
of 16 tasks. Agents follow a ReAct interaction loop using Bash and
Python in an isolated environment, with libraries such as
\texttt{openpyxl} and \texttt{pandas}. The agent produces a reusable
Python script that receives input and output
workbook paths from the evaluator.

Evaluation requires successful script execution and output-file
generation. LibreOffice recalculates formulas in the output workbook,
after which the evaluator compares cell values in the specified
worksheets and answer regions against the reference answers.
Numerical values are rounded to two decimal places for comparison.
A task is counted as successful only if all its evaluation cases pass.

\paragraph{Protocol for Figure~\ref{fig:initialization-motivation}.}
Figure~\ref{fig:initialization-motivation} presents a single-run motivation experiment on ALFWorld. Panel (a) reports one run per method--initialization configuration, while panel (b) shows validation performance over six training epochs from D3 initialization. Individual trajectories preserve within-run fluctuations that may be obscured by averaging across runs. Table~\ref{tab:initialization-results} provides complementary results averaged over three independent full learning runs under the main experimental protocol.

\subsection{Execution Statistics}
\label{app:process-statistics}

\paragraph{Candidate success coverage.}
The candidate analysis uses two ALFWorld runs with identical training tasks, batch order, and environment seeds, with no infrastructure failures. Counts follow each task's batch-specific skill versions. They describe candidate executions used during learning and should not be merged with ordinary learning rollouts or final test evaluations. For Ours, the revised and reconstructed candidates succeed on 58 and 56 tasks, respectively, with three revision-only successes and one reconstruction-only success. For double revision, each candidate succeeds on 52 tasks, with three exclusive successes for each candidate.

The methods evolve different parent skills and collect different experience, so the comparison describes their learning runs rather than isolating generation on identical experience. The coverage difference is concentrated in the fifth batch. Table~\ref{tab:batch-coverage} reports coverage by batch. The two-candidate union covers 59 tasks for Ours and 55 for double revision; adding the pre-update parent raises these counts to 60 and 57. Coverage only records whether one of the already executed skills succeeds. It neither specifies a deployable selection rule nor establishes that recombination achieves the same success rate.

\begin{table}[tbp]
\centering
\caption{Success coverage by training batch on ALFWorld. Each batch contains 12 tasks. ``Candidates'' denotes the two generated skills; ``+ parent'' also includes the pre-update skill.}
\label{tab:batch-coverage}
\begin{tabular}{lrrrr}
\toprule
& \multicolumn{2}{c}{Ours} & \multicolumn{2}{c}{Double revision} \\
\cmidrule(lr){2-3}\cmidrule(lr){4-5}
Batch & Candidates & + parent & Candidates & + parent \\
\midrule
1 & 12 & 12 & 12 & 12 \\
2 & 12 & 12 & 12 & 12 \\
3 & 12 & 12 & 12 & 12 \\
4 & 11 & 12 & 12 & 12 \\
5 & 12 & 12 & 7 & 9 \\
\bottomrule
\end{tabular}
\end{table}

\paragraph{Repair and regression rates.}
Figure~\ref{fig:repair-regression} uses three full learning runs per method and benchmark and compares before-and-after task outcomes on each benchmark's fixed validation set: 60 tasks for ALFWorld and 57 for AppWorld. For each batch $k$, the comparison is between the skill $\omega_k$ used at the start of the batch and the updated skill $\omega_{k+1}$ actually used to continue learning on the next batch. Let $N_F$ and $N_S$ denote the numbers of failures and successes under $\omega_k$. Let $N_{F\to S}$ count failures that become successes under $\omega_{k+1}$, and $N_{S\to F}$ count successes that become failures. We define
\[
\text{Repair rate}=\frac{N_{F\to S}}{N_F}\times 100\%,
\qquad
\text{Regression rate}=\frac{N_{S\to F}}{N_S}\times 100\%.
\]
Repair rate thus measures the fraction of previously failed tasks that are solved after the update, while regression rate measures the fraction of previously successful tasks that fail after the update. Higher repair and lower regression are preferable.

\subsection{Preference Progress and Execution-Gain Diagnostic}
\label{app:preference-improvement}

\paragraph{Preference-pair improvement.}
For each method and benchmark, we use three independent full learning runs with five batches per run, giving 15 batch instances. In this diagnostic, $k$ indexes these run--batch instances. Let $\mathcal K_3$ contain only the instances that actually produce three scorable generated candidates. Batches that stop before producing three such candidates are excluded, and failed generation or scoring attempts do not count as valid candidates. For each eligible batch, write $\omega_{k,1}^{\mathrm{cand}}$, $\omega_{k,2}^{\mathrm{cand}}$, and $\omega_{k,3}^{\mathrm{cand}}$ for the three scorable candidates in generation order. All three are evaluated on the same fixed preference evidence $\mathcal E_k$. For $e\in\mathcal E_x$, the task-balanced weight is $q_{k,e}=1/(|\mathcal X_k^\Delta|\,|\mathcal E_x|)$, matching Equation~\eqref{eq:7}. For transitions $j\in\{2,3\}$, the weighted fraction of pairs improving over the preceding candidate is
\begin{equation}
R_{k,j}=\sum_{e\in\mathcal E_k}q_{k,e}\,
\mathbf{1}\!\left[\ell_e(\omega_{k,j}^{\mathrm{cand}})<\ell_e(\omega_{k,j-1}^{\mathrm{cand}})\right].
\tag{B1}\label{eq:B1}
\end{equation}

The upper block of Table~\ref{tab:preference-improvement} reports $100\overline R$, where $\overline R=|\mathcal K_3|^{-1}\sum_{k\in\mathcal K_3}(R_{k,2}+R_{k,3})/2$, and $100\overline S$, where
\begin{equation}
\overline S=\frac{1}{|\mathcal K_3|}\sum_{k\in\mathcal K_3}
\sum_{e\in\mathcal E_k}q_{k,e}\,
\mathbf{1}\!\left[\ell_e(\omega_{k,3}^{\mathrm{cand}})<\ell_e(\omega_{k,2}^{\mathrm{cand}})<\ell_e(\omega_{k,1}^{\mathrm{cand}})\right].
\tag{B2}\label{eq:B2}
\end{equation}

Thus, Avg. averages the improvement fractions for transitions $1\to2$ and $2\to3$, while Consist. counts the same preference pairs improving at both transitions. Neither measure requires $\omega_{k,1}^{\mathrm{cand}}$ to improve over the base. Scorable rejected and repeated candidates remain in sequence, ties do not count as improvements, and no running-best replacement is applied. Eligible batches are pooled across the three runs and receive equal weight after task balancing within each batch, rather than weighting runs equally regardless of their eligible-batch counts. These are descriptive statistics conditional on producing three scorable candidates. The eligible batches and preference evidence need not coincide across methods, and these rates measure the frequency rather than the magnitude of loss reductions.

\paragraph{Execution-gain diagnostic: configuration.}
To examine whether preference differences identify useful editing evidence, we compare preference-guided and uniform case sampling from saved Skill-CoE recombination states.
For each benchmark, we use three independent full learning runs and retain five states per run, one from each training batch.
At each state, each setting generates three edited skills, giving 45 candidates per setting per benchmark.
These are repeated proposals from the same saved state, not successive learning updates; this diagnostic uses all five states per run rather than the $\mathcal K_3$ subset above.
Within each paired comparison, the base, donor, eligible case sets, case counts, replay material, and generation configuration are shared.
The only intervention is sampling within the improvement and preservation categories: preference-guided sampling uses the loss-difference weights in Equation~\eqref{eq:A2}, whereas uniform sampling gives equal weight to eligible cases in the same category.
Category membership and the remaining recombination procedure are unchanged.

All generated edits are executed on the fixed validation sets: 60 tasks for ALFWorld and 57 for AppWorld.
Every generated candidate contributes to the diagnostic; no loss-based or validation-based acceptance filtering or best-candidate selection is applied.
The diagnostic outcomes are not fed back into candidate generation or the saved learning trajectories.
The lower block of Table~\ref{tab:preference-improvement} therefore reports validation-set execution gains from this controlled diagnostic, separately from the final test results.

\paragraph{Execution-gain calculation.}
Let $b$ index the benchmark, $r\in\{1,2,3\}$ the full learning run, $k\in\{1,\ldots,5\}$ the saved state, $t\in\{1,2,3\}$ the generation repetition, and $a\in\{\mathrm{guided},\mathrm{uniform}\}$ the sampling setting.
Write $\omega_{b,r,k,t}^{(a)}$ for the generated skill and $\omega_{b,r,k}^{\mathrm{base}}$ for the shared base.
For validation set $\mathcal V_b$, let $y_{b,x}(\omega)\in\{0,1\}$ indicate task success under skill $\omega$, using the ALFWorld SR or AppWorld TGC criterion.
The percentage score and the execution gain in percentage points are
\begin{equation}
\begin{aligned}
P_b(\omega)
&=\frac{100}{|\mathcal V_b|}\sum_{x\in\mathcal V_b}y_{b,x}(\omega),\\
g_{b,r,k,t}^{(a)}
&=P_b\!\left(\omega_{b,r,k,t}^{(a)}\right)
-P_b\!\left(\omega_{b,r,k}^{\mathrm{base}}\right).
\end{aligned}
\tag{B3}\label{eq:B3}
\end{equation}
Thus, the reference for each gain is the same state's recombination base, not the preceding generated candidate or the initial skill library.
We first average the three repetitions within each state, then the five states within each run, and finally the three runs:
\begin{equation}
\begin{aligned}
\overline g_{b,r}^{(a)}
&=\frac{1}{5}\sum_{k=1}^{5}\left(\frac{1}{3}\sum_{t=1}^{3}g_{b,r,k,t}^{(a)}\right),\\
\overline g_b^{(a)}
&=\frac{1}{3}\sum_{r=1}^{3}\overline g_{b,r}^{(a)}.
\end{aligned}
\tag{B4}\label{eq:B4}
\end{equation}
The reported entries are these means, $\overline g_b^{(a)}$.
Preference-guided sampling yields gains of 5.19 and 3.59 points on ALFWorld and AppWorld, respectively, versus 3.00 and 1.72 for uniform sampling.
The corresponding mean advantages are 2.19 and 1.87 points.
With the other recombination inputs held fixed, these mean differences support using loss differences to prioritize evidence within each category.

\subsection{Ablation Variants}
\label{app:ablation-variants}

All variants start from empty initialization and follow the same five-batch learning and validation protocol as Skill-CoE (Section~\ref{sec:experimental-setup}).

\paragraph{Core components.}
Double revision (DR) retains the first revision path unchanged. In the second path, it retains trajectory analysis but replaces independent skill synthesis with revision conditioned on the current skill and the extracted lessons. Skill-CoE and DR therefore share the same candidate-generation structure: one call in the first path and two calls (trajectory analysis followed by generation) in the second. The intervention changes the second path from independent synthesis to revision of the existing skill, while retaining the analysis stage and the number of generation calls.

Unpaired outcomes (UP) retains revision, reconstruction, and trajectory collection, but uses each trajectory and its own success or failure outcome as the feedback unit. For every comparison task $x\in\mathcal X_k$, it keeps all three execution records from the current, revised, and reconstructed skills, including tasks on which all three succeed or all three fail. For the binary success criteria used in the ALFWorld and AppWorld ablations, let $y_i\in\{0,1\}$ indicate whether trajectory $\tau_i$ succeeds. Using the recorded-action score in Equation~\eqref{eq:5}, UP replaces the pairwise objective with
\begin{equation}
\begin{aligned}
\ell_i^{\mathrm{UP}}(\omega)
&=-\log\sigma\!\left((2y_i-1)
\big[s(\omega;\tau_i)-s(\omega_k;\tau_i)\big]\right),\\
\mathcal L_{\mathrm{UP}}(\omega)
&=\frac{1}{|\mathcal X_k|}
\sum_{x\in\mathcal X_k}
\frac{1}{|\mathcal R_x|}\sum_{i\in\mathcal R_x}\ell_i^{\mathrm{UP}}(\omega).
\end{aligned}
\tag{B5}\label{eq:up-objective}
\end{equation}
Here, $\mathcal R_x$ indexes the three execution records for task $x$. All candidates are scored on the same fixed records, with $\omega_k$ remaining the scoring reference throughout the search. The objective encourages increased support for successful trajectories and decreased support for failed trajectories relative to this reference. Averaging first within each task and then across tasks preserves task-balanced weighting.

UP retains the base, donor, case-selection, and search-acceptance procedures, substituting the single-trajectory losses throughout. The base minimizes $\mathcal L_{\mathrm{UP}}$ over $\{\omega_k,\omega^{\mathrm{rev}},\omega^{\mathrm{rec}}\}$. Donor and case selection use task-weighted differences in $\ell_i^{\mathrm{UP}}$ between the base and other skills in place of pairwise loss differences. Behavioral analysis extracts lessons from individual successful or failed trajectories without winner--loser comparisons. The search accepts the first candidate satisfying $\mathcal L_{\mathrm{UP}}(\omega^{\mathrm{cand}})<\mathcal L_{\mathrm{UP}}(\omega^{\mathrm{base}})$; if no attempt improves on the base, the base becomes the next learning skill. Successful replay and the search-attempt limit are unchanged, and validation only selects the final checkpoint. Thus, UP still compares skills, but removes comparisons between trajectories from both scoring and behavioral analysis.

UP does not use the full method's early return when $\mathcal E_k=\varnothing$. It continues searching even when no within-task preference pair could be formed, since all-success and all-failure records still define the single-trajectory objective. If no usable scoring records are available, the update is skipped.

No recombination (NR) retains candidate generation, comparison executions, preference construction, and scoring, but omits recombination. It selects the lowest-loss skill from $\{\omega_k,\omega^{\mathrm{rev}},\omega^{\mathrm{rec}}\}$ using Equation~\eqref{eq:7}, corresponding to the base selection in Section~\ref{sec:4.3.2}. The selected skill is used directly as $\omega_{k+1}$, without generating or searching over recombined candidates.

\paragraph{Recombination design.}
Simplified recombination (SR) fixes the revised skill $\omega^{\mathrm{rev}}$ as the base and the reconstructed skill $\omega^{\mathrm{rec}}$ as the donor, samples cases uniformly, and directly generates local edits without the intermediate behavioral analysis, rule alignment, and edit planning stages. Random recombination (RR) retains staged generation but randomly selects the base, donor, and improvement (ABSORB) and preservation (RETAIN) cases. This variant evaluates their joint selection strategy. Without replay (WR) removes only the additional successful cases supplied to the recombination generator; improvement and preservation preference pairs are retained. Single-stage generation (SG) keeps the original base, donor, and case selection, including successful replay, but passes the selected skills and cases directly to the editor instead of performing behavioral analysis, rule alignment, and edit planning.

\paragraph{Computation and comparison settings.}
Skill-CoE uses a maximum of $J=3$ generation attempts, while SR
uses $J=9$ to allocate more attempts to its simpler generation
procedure. SR retains the same
candidate-scoring procedure, loss-based acceptance rule, and
validation protocol. Both methods stop at the first scored candidate
whose loss is lower than that of their respective base. The SR results in
Table~\ref{tab:recombination-ablations} use this setting.
WR and SG retain the same candidate-scoring procedure, loss-based
acceptance rule, and maximum number $J$ of generation attempts as
Skill-CoE, following the common validation protocol described above.

Table~\ref{tab:sr-learning-tokens} reports measured input and output
token usage during learning, averaged over three runs using the accounting convention of
Table~\ref{tab:learning-cost}. Summing input and output tokens, SR
uses 20.761M tokens on ALFWorld versus 22.153M for Skill-CoE
(6.3\% fewer), and 29.696M on AppWorld versus 29.259M
(1.5\% more). These measurements support comparable observed
learning token costs, alongside the performance comparison in
Table~\ref{tab:recombination-ablations}.

\begin{table}[tbp]
\centering
\caption{Learning token usage (millions) for Skill-CoE ($J=3$) and simplified recombination (SR, $J=9$).}
\label{tab:sr-learning-tokens}
\begin{tabular}{lrrrr}
\toprule
& \multicolumn{2}{c}{Skill-CoE} & \multicolumn{2}{c}{SR} \\
\cmidrule(lr){2-3}\cmidrule(lr){4-5}
Environment & Input & Output & Input & Output \\
\midrule
ALFWorld & 21.87 & 0.283 & 20.52 & 0.241 \\
AppWorld & 28.85 & 0.409 & 29.31 & 0.386 \\
\bottomrule
\end{tabular}
\end{table}

\subsection{Repeated-Run Statistics}
\label{app:repeated-runs}

\paragraph{Independent runs and randomness.}
The three-run experiments use master random seeds 42, 43, and 44. For each method and experimental setting, runs share the data splits, the order in which training tasks are first encountered, the test tasks, and the initial skill file (empty for empty-initialization experiments). The model, prompts, decoding parameters, interaction budgets, and number of updates are also fixed across runs. The master seeds control stochastic steps including case sampling, random candidate selection, and knowledge generation. Each run independently collects training experience, updates its knowledge, selects its checkpoint, and performs final testing. Trajectories and learned knowledge produced in one run are not reused in another.

Tables~\ref{tab:initialization-runs-alfworld} and~\ref{tab:initialization-runs-appworld} supplement Table~\ref{tab:initialization-results} with performance standard deviations. Mean $\Delta$ averages gains over D1--D3. Table~\ref{tab:ablation-runs} provides the corresponding statistics for Tables~\ref{tab:component-ablations} and~\ref{tab:recombination-ablations}. Gains and changes report means only. Scores and changes are rounded separately, so differences between displayed means may differ by 0.01 points from the reported changes.

\paragraph{Statistics for Figure~\ref{fig:robustness}.}
Panel (a) reports mean test SR over three independent full learning runs for each method--backbone setting. In panel (b), each small dot is the three-run mean for one initialization configuration. For each method and construction scheme, the large dot is the average of the three configuration means, and the bar spans their minimum and maximum. The ranges therefore summarize sensitivity across initialization configurations after averaging over runs within each configuration.

\begin{table}[tbp]
\centering
\caption{ALFWorld performance and learning gains across initial skills. Scores are mean $\pm$ SD (\%) over three runs; gains are means in points.}
\label{tab:initialization-runs-alfworld}
\begingroup
\small
\setlength{\tabcolsep}{3pt}
\begin{tabular}{@{}lrrrrrrr@{}}
\toprule
& \multicolumn{2}{c}{D1} & \multicolumn{2}{c}{D2} & \multicolumn{2}{c}{D3} & Mean $\Delta$ \\
\cmidrule(lr){2-3}\cmidrule(lr){4-5}\cmidrule(lr){6-7}
Method & SR & $\Delta$ & SR & $\Delta$ & SR & $\Delta$ & \\
\midrule
ExpeL & $87.31\,\pm\,1.49$ & $+2.24$ & $78.36\,\pm\,0.75$ & $-1.49$ & $81.34\,\pm\,1.29$ & $+2.99$ & $+1.24$ \\
ACE & $86.57\,\pm\,2.69$ & $+0.75$ & $79.85\,\pm\,3.42$ & $+5.97$ & $84.83\,\pm\,3.02$ & $+4.23$ & $+3.65$ \\
SkillOpt & $88.56\,\pm\,2.28$ & $+3.48$ & $83.83\,\pm\,3.02$ & $+4.73$ & $82.09\,\pm\,2.59$ & $+3.73$ & $+3.98$ \\
Skill-Pro & $85.82\,\pm\,3.95$ & $+2.24$ & $80.60\,\pm\,2.99$ & $+2.99$ & $73.88\,\pm\,3.42$ & $-1.49$ & $+1.24$ \\
\midrule
Skill-CoE & $\mathbf{91.29}\,\pm\,2.28$ & $\mathbf{+5.47}$ & $\mathbf{88.31}\,\pm\,1.72$ & $\mathbf{+6.22}$ & $\mathbf{90.05}\,\pm\,1.55$ & $\mathbf{+7.96}$ & $\mathbf{+6.55}$ \\
\bottomrule
\end{tabular}
\endgroup
\end{table}

\begin{table}[tbp]
\centering
\caption{AppWorld performance and learning gains across initial skills. Scores are mean $\pm$ SD (\%) over three runs; gains are means in points.}
\label{tab:initialization-runs-appworld}
\begingroup
\small
\setlength{\tabcolsep}{3pt}
\begin{tabular}{@{}lrrrrrrr@{}}
\toprule
& \multicolumn{2}{c}{D1} & \multicolumn{2}{c}{D2} & \multicolumn{2}{c}{D3} & Mean $\Delta$ \\
\cmidrule(lr){2-3}\cmidrule(lr){4-5}\cmidrule(lr){6-7}
Method & TGC & $\Delta$ & TGC & $\Delta$ & TGC & $\Delta$ & \\
\midrule
ExpeL & $80.56\,\pm\,2.09$ & $\mathbf{+6.75}$ & $78.17\,\pm\,2.81$ & $+1.98$ & $78.77\,\pm\,2.41$ & $+0.20$ & $+2.98$ \\
ACE & $79.76\,\pm\,3.15$ & $+1.79$ & $75.99\,\pm\,3.96$ & $-0.79$ & $82.14\,\pm\,3.62$ & $+3.57$ & $+1.52$ \\
SkillOpt & $81.15\,\pm\,1.91$ & $+4.37$ & $75.20\,\pm\,2.09$ & $-4.56$ & $83.53\,\pm\,2.41$ & $+3.77$ & $+1.19$ \\
Skill-Pro & $80.16\,\pm\,3.44$ & $+1.59$ & $79.56\,\pm\,2.94$ & $+0.99$ & $78.37\,\pm\,2.48$ & $+2.78$ & $+1.79$ \\
\midrule
Skill-CoE & $\mathbf{81.55}\,\pm\,2.38$ & $+2.98$ & $\mathbf{80.36}\,\pm\,2.15$ & $\mathbf{+2.38}$ & $\mathbf{86.31}\,\pm\,1.57$ & $\mathbf{+5.36}$ & $\mathbf{+3.57}$ \\
\bottomrule
\end{tabular}
\endgroup
\end{table}

\begin{table}[tbp]
\centering
\caption{Ablation results and changes from Skill-CoE. Scores are mean $\pm$ SD (\%) over three runs; changes are means in points.}
\label{tab:ablation-runs}
\begingroup
\small
\setlength{\tabcolsep}{3pt}
\begin{tabular}{@{}lrrrrrr@{}}
\toprule
& \multicolumn{2}{c}{ALFWorld} & \multicolumn{4}{c}{AppWorld} \\
\cmidrule(lr){2-3}\cmidrule(lr){4-7}
Method & SR & Change & TGC & Change & SGC & Change \\
\midrule
Skill-CoE & $\mathbf{93.03}\,\pm\,1.88$ & $0.00$ & $\mathbf{85.71}\,\pm\,2.06$ & $0.00$ & $\mathbf{73.81}\,\pm\,2.73$ & $0.00$ \\
DR & $84.58\,\pm\,2.40$ & $-8.46$ & $80.75\,\pm\,2.75$ & $-4.96$ & $66.07\,\pm\,3.57$ & $-7.74$ \\
UP & $87.81\,\pm\,2.28$ & $-5.22$ & $79.17\,\pm\,3.15$ & $-6.55$ & $63.10\,\pm\,4.12$ & $-10.71$ \\
NR & $83.58\,\pm\,2.99$ & $-9.45$ & $77.58\,\pm\,2.48$ & $-8.13$ & $61.90\,\pm\,3.72$ & $-11.90$ \\
\midrule
SR & $85.57\,\pm\,2.62$ & $-7.46$ & $78.37\,\pm\,2.81$ & $-7.34$ & $67.86\,\pm\,3.09$ & $-5.95$ \\
RR & $86.07\,\pm\,3.11$ & $-6.97$ & $80.16\,\pm\,3.05$ & $-5.56$ & $65.48\,\pm\,4.49$ & $-8.33$ \\
WR & $90.30\,\pm\,2.69$ & $-2.74$ & $81.55\,\pm\,2.38$ & $-4.17$ & $70.24\,\pm\,3.72$ & $-3.57$ \\
SG & $87.81\,\pm\,2.15$ & $-5.22$ & $82.74\,\pm\,2.59$ & $-2.98$ & $64.29\,\pm\,3.57$ & $-9.52$ \\
\bottomrule
\end{tabular}
\endgroup
\end{table}

\subsection{Effect of Validation-Based Update Acceptance}
\label{app:validation-gate}

We compare the default Skill-CoE update with a variant that adds the validation-based acceptance rule in Equation~\eqref{eq:A7}. The default method continues learning from each search output and saves the best-validation skill version for final testing. The additional rule instead requires the search output to improve validation return over the current skill before it can be used for the next batch. This comparison examines whether restricting intermediate updates by immediate validation improvement benefits skill evolution.

\begin{table}[tbp]
\centering
\caption{Effect of validation-based update acceptance. Results are mean $\pm$ standard deviation of test performance (\%) over three independent learning runs. The default method uses validation for final skill selection; the A7 variant additionally uses it to accept or reject learning updates.}
\label{tab:validation-gate}
\begin{tabular}{@{}lrrr@{}}
\toprule
& ALFWorld & \multicolumn{2}{c}{AppWorld} \\
\cmidrule(lr){2-2}\cmidrule(lr){3-4}
Method & SR $\uparrow$ & TGC $\uparrow$ & SGC $\uparrow$ \\
\midrule
Skill-CoE
& $\mathbf{93.03}\,\pm\,1.88$ & $\mathbf{85.71}\,\pm\,2.06$ & $\mathbf{73.81}\,\pm\,2.73$ \\
Skill-CoE + A7
& $92.54\,\pm\,1.49$ & $84.72\,\pm\,1.82$ & $70.83\,\pm\,2.73$ \\
\bottomrule
\end{tabular}
\end{table}

Adding validation-based update acceptance lowers mean ALFWorld SR by 0.50 points and AppWorld TGC and SGC by 0.99 and 2.98 points, respectively (Table~\ref{tab:validation-gate}). Thus, filtering intermediate updates by validation return provides no additional benefit in these experiments.

A skill with lower overall validation return may still contain useful procedures for individual tasks. Within-task preferences guide Skill-CoE in identifying local strengths and combining complementary procedures, while subsequent experience supports further revision and reconstruction. Immediate validation improvement therefore need not capture the value of an intermediate skill for later learning. A strict acceptance rule may discard these intermediate versions and restrict subsequent improvement.

\subsection{Cost and Gain Normalization}
\label{app:learning-cost}

\paragraph{Training rollout budget.}
For the main learning-method comparisons, we match the number of task executions on the training sets. Skill-CoE executes both candidates on every task in the current batch ($\mathcal X_k=\mathcal T_k$). Each batch therefore accounts for $3|\mathcal T_k|$ training rollouts: $|\mathcal T_k|$ under the current skill for experience collection and $2|\mathcal T_k|$ under the two generated candidates. The current-skill records are reused for comparison without re-execution. Skill-CoE runs for one epoch, while the learning baselines run for three epochs on the same tasks. The executed training rollout counts per run are 180, 135, 180, and 240 on ALFWorld, AppWorld, ScienceWorld, and SpreadsheetBench, respectively (Table~\ref{tab:learning-cost}). Local editing and probability scoring reuse recorded trajectories without additional training rollouts.

\paragraph{Learning token accounting.}
The input and output token counts in Tables~\ref{tab:learning-cost} and~\ref{tab:sr-learning-tokens} are means over three independent full learning runs. They cover training interactions and knowledge-update computation, including candidate probability scoring and tokens consumed by failed calls and retries. Validation and test evaluation are outside this learning-stage accounting. We compare the measured token costs at matched training rollout budgets.

\paragraph{LLM call accounting.}
Table~\ref{tab:learning-calls} reports LLM calls averaged over the same three independent full learning runs and rounded to integers. Counts include training interactions and knowledge updates, including probability scoring, failed calls, and retries. As with the token statistics, validation and test evaluation are excluded. At the matched training rollout counts, Skill-CoE uses approximately 1.93--2.66$\times$ the calls of ExpeL and 1.05--1.11$\times$ those of Skill-Pro across the four benchmarks.

\begin{table}[tbp]
\centering
\caption{Mean LLM calls during learning over three independent runs, rounded to integers. Validation and test evaluation are excluded.}
\label{tab:learning-calls}
\begingroup
\small
\setlength{\tabcolsep}{6pt}
\begin{tabular}{@{}lrrrr@{}}
\toprule
Method & ALFWorld & AppWorld & ScienceWorld & SpreadsheetBench \\
\midrule
ExpeL & 3,825 & 2,340 & 3,384 & 1,883 \\
ACE & 3,750 & 2,430 & 4,986 & 2,484 \\
SkillOpt & 5,381 & 4,106 & 4,899 & 2,248 \\
Skill-Pro & 7,384 & 5,918 & 6,087 & 3,941 \\
\midrule
Skill-CoE & 7,826 & 6,226 & 6,535 & 4,392 \\
\bottomrule
\end{tabular}
\endgroup
\end{table}

\paragraph{Cost and gain normalization.}
For each benchmark $b$ and method $m$, we sum the input and output token counts in Table~\ref{tab:learning-cost} to obtain the learning token cost $C_{b,m}$. ExpeL provides a separate reference within each benchmark. Let $P_{b,m}$ denote the final primary score on a 0--100 scale: SR for ALFWorld and SpreadsheetBench, TGC for AppWorld, and AS for ScienceWorld. We define
\begin{equation}
C_{b,m}=T^{\mathrm{in}}_{b,m}+T^{\mathrm{out}}_{b,m},\qquad
r_{b,m}=\frac{C_{b,m}}{C_{b,\mathrm{ExpeL}}},\qquad
g_{b,m}=\frac{P_{b,m}-P_{b,\mathrm{ExpeL}}}{100-P_{b,\mathrm{ExpeL}}}.
\tag{B6}\label{eq:cost-gain-normalization}
\end{equation}
Figure~\ref{fig:learning-cost} plots $(r_{b,m},100g_{b,m})$, placing ExpeL at $(1,0)$. The vertical coordinate measures the percentage of the score gap between ExpeL and the benchmark maximum that a method closes. For ScienceWorld, this is a gap in average environment score rather than a task failure rate. Token cost is reported as token volume, without weighting input and output tokens by API prices.

For methods with $r_{b,m}>1$, the gain per relative increase in token cost is
\begin{equation}
\eta_{b,m}=\frac{g_{b,m}}{r_{b,m}-1}.
\tag{B7}\label{eq:incremental-token-gain}
\end{equation}
The dashed rays satisfy $y=100\eta(x-1)$ for $\eta\in\{0.25,0.5,1\}$. Larger $\eta$ indicates more score-gap reduction per fractional increase in token cost relative to ExpeL. These rays compare observed outcomes at the reported budgets. Points with $r<1$ retain their cost-saving positions, and negative gains are shown below zero; we do not assign an incremental-cost coefficient when $r\leq1$. All ratios are computed from the token counts and scores before rounding the derived values for presentation.

\subsection{Learning from Misleading Initial Skills}
\label{app:misleading-initialization}

To test recovery from incorrect prior knowledge, we replace five of the 17 strategy rules in the Easy initial library for ALFWorld and four of the 12 for AppWorld with explicitly incorrect guidance, retaining the remaining knowledge and skill structure. ALFWorld modifications encourage holding two objects simultaneously, retrying actions on closed containers, or swapping heating and cooling procedures. AppWorld modifications treat the first page as complete, replace missing fields with zero or false, or process all returned records without checking contact relations and time ranges. We compare ExpeL, ACE, SkillOpt, Skill-Pro, and Skill-CoE after learning from these modified libraries. For each method, $\Delta$ measures the mean gain over its own performance before learning with the misleading initialization.

\begin{table}[tbp]
\centering
\caption{Learning from misleading initial skills. Final scores are mean $\pm$ SD (\%); $\Delta$ is the mean gain from the misleading initialization in points.}
\label{tab:misleading-initialization}
\begingroup
\small
\setlength{\tabcolsep}{6pt}
\begin{tabular}{@{}lrrrr@{}}
\toprule
& \multicolumn{2}{c}{ALFWorld} & \multicolumn{2}{c}{AppWorld} \\
\cmidrule(lr){2-3}\cmidrule(lr){4-5}
Method & SR & $\Delta$ & TGC & $\Delta$ \\
\midrule
ExpeL & $85.82\,\pm\,1.29$ & $-1.49$ & $68.25\,\pm\,2.41$ & $-6.75$ \\
ACE & $86.32\,\pm\,3.02$ & $+6.47$ & $77.18\,\pm\,3.44$ & $+4.56$ \\
SkillOpt & $82.34\,\pm\,2.62$ & $+1.74$ & $73.61\,\pm\,1.91$ & $+0.40$ \\
Skill-Pro & $72.39\,\pm\,3.25$ & $-9.70$ & $77.58\,\pm\,3.28$ & $+1.98$ \\
\midrule
Skill-CoE & $\mathbf{91.04}\,\pm\,1.97$ & $\mathbf{+8.96}$ & $\mathbf{82.54}\,\pm\,2.09$ & $\mathbf{+8.13}$ \\
\bottomrule
\end{tabular}
\endgroup
\end{table}

Skill-CoE achieves the highest final performance and learning gains on both benchmarks (Table~\ref{tab:misleading-initialization}), reaching 91.04\% SR on ALFWorld and 82.54\% TGC on AppWorld, with gains of 8.96 and 8.13 points, respectively. Recovery varies across baselines: ExpeL loses 1.49 and 6.75 points on the two benchmarks, and Skill-Pro loses 9.70 points on ALFWorld. These results support Skill-CoE's ability to improve task performance despite incorrect initial rules.

\subsection{Longer Learning Horizons}
\label{app:longer-horizons}

We extend learning from empty initialization on ALFWorld by increasing the number of epochs over the same training task set to $2\times$ and $3\times$ the original budget. We compare Skill-CoE with SkillOpt and Skill-Pro, with the $1\times$ setting corresponding to Table~\ref{tab:empty-init-results}.

Longer learning follows the independent-run protocol in Appendix~\ref{app:repeated-runs}. Each seed starts an independent complete long-horizon run from the initial knowledge state. Within a run, the updated knowledge carries forward across epoch boundaries without resetting. Repeated training tasks are executed again to collect fresh trajectories; trajectories from earlier epochs are not substituted for these executions. For each evaluated budget, we select the skill version with the highest validation return among those produced within that budget and evaluate it on the test set with its knowledge frozen.

\begin{table}[tbp]
\centering
\caption{ALFWorld test SR (\%) of validation-selected checkpoints at each learning budget, reported as mean $\pm$ SD over three runs.}
\label{tab:longer-horizons}
\begingroup
\small
\setlength{\tabcolsep}{8pt}
\begin{tabular}{@{}lrrr@{}}
\toprule
Method & $1\times$ & $2\times$ & $3\times$ \\
\midrule
SkillOpt & $86.07\,\pm\,2.62$ & $86.57\,\pm\,2.24$ & $84.08\,\pm\,3.02$ \\
Skill-Pro & $85.82\,\pm\,3.42$ & $83.08\,\pm\,3.83$ & $86.32\,\pm\,3.11$ \\
\midrule
Skill-CoE & $\mathbf{93.03}\,\pm\,1.88$ & $\mathbf{93.53}\,\pm\,1.72$ & $\mathbf{92.79}\,\pm\,2.15$ \\
\bottomrule
\end{tabular}
\endgroup
\end{table}

Across the three budgets, Skill-CoE's validation-selected checkpoints achieve the highest mean test SR, with a range of only 0.74 points, compared with 2.49 and 3.24 for SkillOpt and Skill-Pro, respectively (Table~\ref{tab:longer-horizons}). SkillOpt's selected-checkpoint test SR decreases at $3\times$, while Skill-Pro's decreases at $2\times$ before recovering at $3\times$. These results support the robustness of Skill-CoE's selected-checkpoint performance to the evaluated learning budgets.

\clearpage
\section{Prompt Templates}
\label{app:prompt-templates}

We report the method-specific prompts for alternative update exploration and contrast-guided recombination. Braced fields denote runtime inputs, and separately invoked stages are marked explicitly. The recombination templates below describe the donor-based path in Section 3.3; sampling, probability scoring, document assembly, and search acceptance are performed by the implementation, not by these prompts.

\begin{skillprompt}{Prompt Template for Revision and Independent Reconstruction}
\textbf{Revision channel --- one generation call}

\textbf{System instruction:} Write reusable procedural knowledge. Return only
the complete document as plain Markdown text.

\textbf{Inputs:} Current skill document: \promptfield{current_skill};
successful and failed execution experience: \promptfield{batch_experience};
document budget: \promptfield{max_tokens}.

\textbf{Instructions:} Revise the existing document using both successful and
failed execution evidence. Preserve useful procedures and correct unsupported
ones. Organize reusable skills with initiation conditions, procedural steps,
and termination conditions. Do not include task IDs or instance-specific
answers. Keep the complete document within the supplied token budget.

\textbf{Response requirements:} Output the complete revised document, without
a JSON wrapper, an outer code fence, or introductory commentary.

\medskip\hrule\medskip
\textbf{Reconstruction channel --- two separate calls}

\textbf{Call 1: Independent trajectory analysis}

\textbf{System instruction:} Extract reusable procedures from observed actions
and outcomes.

\textbf{Input:} Execution experience: \promptfield{batch_experience}.

\textbf{Instructions:} For each trajectory separately, explain useful behavior
and observed failure. Distinguish observed evidence from proposed remedies.
Do not infer or quote a prior skill document.

\textbf{Response requirements:} Return per-trajectory lessons grounded in the
observed actions and outcomes.

\textbf{Call 2: Independent skill synthesis}

\textbf{System instruction:} Write reusable procedural knowledge. Return only
the complete document as plain Markdown text.

\textbf{Inputs:} Per-trajectory lessons: \promptfield{trajectory_lessons};
document budget: \promptfield{max_tokens}.

\textbf{Instructions:} Build a complete procedural document independently from
these lessons. Reorganize the procedure as needed. Use initiation conditions,
procedural steps, and termination conditions. Do not include task IDs or
instance-specific answers. Keep the document within the supplied token budget.

\textbf{Response requirements:} Output the complete reconstructed document,
without a JSON wrapper, an outer code fence, or introductory commentary.
\tcblower
\footnotesize\textit{Implementation note.} Both channels use the same batch experience. The reconstruction calls receive
neither the current skill nor the revised candidate; their trajectory views
exclude skill text and direct quotations of it.
\end{skillprompt}

\begin{skillprompt}{Prompt Template for Contrastive Behavioral Analysis}
\textbf{System instruction:} Analyze observed behavior; no skill documents are
provided.

\textbf{Inputs:}
\begin{itemize}[leftmargin=*,nosep]
\item Selected role: \promptfield{role}, either \texttt{ABSORB} (improvement)
or \texttt{RETAIN} (preservation).
\item Cases for one task: \promptfield{cases}, including case identifiers,
task descriptions, preferred and dispreferred trajectories, and outcomes.
\end{itemize}

\textbf{Role-specific instruction:}
\begin{itemize}[leftmargin=*,nosep]
\item \texttt{ABSORB}: Identify reusable winning behavior to absorb and its
applicability.
\item \texttt{RETAIN}: Identify winning behavior and conditions that must be
retained during modification.
\end{itemize}

\textbf{Comparison instructions:}
\begin{enumerate}[leftmargin=*,itemsep=3pt,topsep=3pt]
\item Compare the supplied winning and losing traces together for this task.
Winner/loser labels come from environment outcomes. The editing role comes
from a separate probability comparison and does not identify which document
produced a trajectory.
\item Identify decisive differences in actions, observations, execution order,
and condition judgments. Retain the context needed to explain each finding.
\item Separate observations, hypotheses, and missing evidence. Do not infer
causal credit from terminal success alone or invent unsupported commands.
\item State applicability conditions and evidence limitations. Merge redundant
observations; omit routine steps unless they explain a difference or a
necessary condition. Avoid a step-by-step retelling and generic advice.
\end{enumerate}

\textbf{Response requirements:} Give concise behavioral differences,
applicability conditions, and limitations. Do not assign numeric confidence.
Findings are retained with their task and case identifiers for downstream use.

\medskip\hrule\medskip
\textbf{Successful replay --- a separate analysis call}

\textbf{System instruction:} Extract observed successful procedures.

\textbf{Input:} Successful replay trajectory: \promptfield{successful_trace}.

\textbf{Instructions:} State the successful procedure, its applicability, and
evidence limitations. Do not invent hidden steps or generalize a command
beyond observed support. Retain decisive actions and observations; merge
redundant details without omitting necessary conditions.

\textbf{Response requirements:} Return a concise account of the observed
successful procedure and the conditions under which it is supported.
\tcblower
\footnotesize\textit{Implementation note.} Improvement and preservation cases are analyzed separately, grouping cases
from the same task within each role. Successful replay is analyzed separately
as preservation material. These calls receive neither source skill documents
nor the probability-score matrix (Appendix~\ref{app:A.3}).
\end{skillprompt}

\begin{skillprompt}{Prompt Template for Evidence-to-Rule Alignment}
\textbf{System instruction:} Map behavioral evidence to existing procedural
rules.

\textbf{Inputs:}
\begin{itemize}[leftmargin=*,nosep]
\item Improvement findings: \promptfield{absorb_analysis}.
\item Preservation findings: \promptfield{retain_analysis}.
\item Successful replay findings: \promptfield{success_analysis}.
\item Numbered recombination base: \promptfield{subject_units}.
\item Numbered donor skill: \promptfield{reference_units}.
\end{itemize}

\textbf{Instructions:}
\begin{enumerate}[leftmargin=*,itemsep=5pt,topsep=3pt]
\item For each relevant improvement finding, identify the corresponding donor
unit IDs and summarize their actual rule, including prerequisites, action
order, and termination conditions.
\item Compare the finding with the base units. Determine whether the relevant
content is already covered, missing, or conflicting. Do not propose duplicate
content when the base already covers it.
\item Distinguish transfer supported by a donor rule from new advice inferred
only from trajectories. Explicitly state when no matching donor rule exists.
Do not claim that a donor rule caused a successful outcome.
\item Treat preservation findings and successful procedures as constraints
on what must remain intact, not as a requirement to rewrite every topic.
\item Keep multiple task requirements conjunctive and ordered. Never turn a
required sequence into alternative choices or infer an extra operation from
the destination.
\item Merge overlapping findings. Refer to source text by unit ID and retain
only the rule details needed for the transfer. Preserve necessary
prerequisites, ordering, exceptions, and uncertainty; omit unrelated rules.
\end{enumerate}

\textbf{Response requirements:} Write each distinct finding once as a compact
entry containing:
\begin{itemize}[leftmargin=*,nosep]
\item supporting evidence IDs;
\item donor unit IDs and the relevant rule;
\item base unit IDs and the coverage gap or conflict;
\item proposed transfer and essential protections.
\end{itemize}
Do not repeat the mapping in a second summary table or reproduce complete
skill documents.
\tcblower
\footnotesize\textit{Implementation note.} Here, \texttt{SUBJECT} denotes the fixed recombination base
$\omega^{\mathrm{base}}$, and \texttt{REFERENCE} denotes the selected donor
$\omega_j^{\mathrm{donor}}$. This donor is distinct from the fixed scoring
reference $\omega_k$ in Equation~\eqref{eq:6}. Base and donor units use separate
\texttt{U} and \texttt{R} identifiers, respectively.
\end{skillprompt}

\begin{skillprompt}{Prompt Template for Skill Modification Planning}
\textbf{System instruction:} Plan procedural knowledge modifications from
behavior analyses.

\textbf{Inputs:}
\begin{itemize}[leftmargin=*,nosep]
\item Behavioral findings: \promptfield{absorb_analysis},
\promptfield{retain_analysis}, and \promptfield{success_analysis}.
\item Evidence-to-rule mapping: \promptfield{rule_transfer}.
\item Numbered fixed base: \promptfield{subject_units}.
\item Previous rejected attempt and feedback, if available:
\promptfield{previous_attempt}.
\end{itemize}

\textbf{Instructions:}
\begin{enumerate}[leftmargin=*,itemsep=5pt,topsep=3pt]
\item Reconcile improvement and preservation analyses by task. Merge
duplicate advice and resolve conflicts using explicit applicability conditions.
\item Use the rule mapping to choose a focused, coherent change addressing
behavior that the base does not yet support. Identify the target unit,
intended change, supporting case IDs, and why the evidence supports it.
\item Mark essential edits separately from deferred suggestions. The editor
can apply at most three unit operations; choose a plan that fits this budget
without silently dropping essential changes.
\item Use previous modifications and preference feedback to explain what to
narrow or undo. Probability changes concern historical-action support; they
are not actual task failures or evidence of a specific rule's causal effect.
Treat explanations of their causes as unverified hypotheses.
\item The supplied base is the only edit starting point. A previous rejected
candidate is an alternative, not the current document. Any useful previous
addition absent from the base must be explicitly re-added; calling it
``preserved'' does not add it.
\item Plan against individual unit contents, not just section headings.
Replacing a heading leaves its existing child lines untouched. Preserve
source conditions, action order, exceptions, and useful unaffected behavior.
Do not introduce unobserved commands.
\end{enumerate}

\textbf{Response requirements:} Return a concise modification plan, not a
final skill document. Specify essential operations, evidence, applicability
conditions, preservation requirements, and deferred suggestions. State
uncertainty or unresolved conflicts when they affect the edit. Do not
reproduce full skills or trajectories, review unrelated rules, or replace
necessary qualifications with vague slogans.
\tcblower
\footnotesize\textit{Implementation note.} The previous-attempt field is empty on the first attempt. Subsequent plans
use feedback about the rejected alternative while retaining the same fixed
base, as in Section~\ref{sec:4.3.3}.
\end{skillprompt}

\begin{skillprompt}{Prompt Template for Local Skill Editing}
\textbf{System instruction:} Propose minimal local edits to the addressed
base; code assembles the final document.

\textbf{Inputs:} Numbered fixed base: \promptfield{subject_units};
modification plan: \promptfield{modification_plan};
assembled-document budget: \promptfield{max_tokens}.

\textbf{Instructions:}
\begin{enumerate}[leftmargin=*,itemsep=4pt,topsep=3pt]
\item Apply the supplied modification plan while preserving unaffected
knowledge. Implement its essential changes against this base only. Rejected
previous candidates are not the edit base.
\item Return at most three edit blocks. Address only base unit IDs. Prefer
\texttt{REPLACE} or \texttt{ADD}; use \texttt{DELETE} only when the selected
evidence supports removing that rule.
\item Preserve useful conditions, exceptions, action order, and conditional
requirements. Do not copy the donor wholesale.
\item A replacement affects only the named unit; neighboring child lines
remain. Do not duplicate those lines inside a replacement heading.
\item The assembled document must fit the supplied token budget. Return
\texttt{NO\_CHANGE} if no edits are needed.
\end{enumerate}

\textbf{Response requirements:} Output only complete edit blocks or
\texttt{NO\_CHANGE}. Do not output JSON, outer code fences, commentary, or
the complete skill document. Use the following syntax; replace placeholder
unit IDs with actual IDs from the supplied base.

\textbf{Replace one unit:}
\begin{verbatim}
<<<REPLACE unit_id>>>
replacement text
<<<END>>>
\end{verbatim}
\textbf{Insert before a unit (use END to append):}
\begin{verbatim}
<<<ADD unit_id>>>
new text
<<<END>>>
\end{verbatim}
\textbf{Delete one unit (empty body):}
\begin{verbatim}
<<<DELETE unit_id>>>

<<<END>>>
\end{verbatim}
\tcblower
\footnotesize\textit{Implementation note.} The editor receives the numbered base and the plan, without raw trajectories
or the donor document. The implementation checks edit syntax, unit IDs, and
the document budget, and assembles the candidate while preserving untouched
units. Scoring and search acceptance remain separate from text generation
(Section~\ref{sec:4.3.3} and Appendix~\ref{app:A.3}).
\end{skillprompt}

\end{document}